%% file: main.tex
\documentclass{article}
\usepackage{microtype}
\usepackage[T1]{fontenc}
\usepackage{amsmath,amssymb,booktabs,graphicx,xcolor}
\usepackage[hidelinks]{hyperref}
\usepackage{url}
\newcommand{\KL}{D_{\mathrm{KL}}}
\newcommand{\E}{\mathbb E}
\PassOptionsToPackage{numbers,super,square,sort&compress}{natbib}
\usepackage[preprint]{icml2026}
\setcitestyle{numbers,super,square,citesep={,}}
\makeatletter
\renewcommand\NAT@citesuper[3]{%
  \ifNAT@swa
    \if*#2*\else#2\NAT@spacechar\fi
    \unskip\kern\p@\textsuperscript{[#1\if*#3*\else,\NAT@spacechar#3\fi]}%
  \else
    #1%
  \fi
  \endgroup
}
\makeatother
\hypersetup{
  pdftitle={Synthetic Corpus Callosum: Generative Affine Relays and the Linear Communication Bandwidth of Language Models},
  pdfauthor={Zida Liang, Wencai Ye, Wenjin Wu, Peng Jiang},
  pdfsubject={Preprint}
}
\icmltitlerunning{Synthetic Corpus Callosum: Generative Affine Relays and Linear Communication Bandwidth}
\begin{document}
\twocolumn[
\icmltitle{Synthetic Corpus Callosum: Generative Affine Relays\texorpdfstring{\\}{ }and the Linear Communication Bandwidth of Language Models}
\begin{icmlauthorlist}
{\bf Zida Liang \quad Wencai Ye \quad Wenjin Wu\textsuperscript{\dag} \quad Peng Jiang}\\\vspace{4pt}
Kuaishou Technology\\
Beijing, China
\end{icmlauthorlist}
\icmlkeywords{Interpretability, representation learning, model stitching, Platonic representation hypothesis}
\vskip 0.3in
]
\makeatletter
\global\icml@noticeprintedtrue
\makeatother
{\let\thefootnote\relax\footnotetext{\hspace*{-\footnotesep}\textsuperscript{\dag}Corresponding author.}}
\raggedbottom
\begin{abstract}
While sparse autoencoders and circuit tracing dissect individual features inside a single model, a deeper macroscopic question remains open: do independently trained language models converge on a shared internal representation so coherent that one frozen model can hand off ongoing multi-step reasoning to another? We introduce \emph{Synthetic Corpus Callosum} (SCC), a generative affine relay joining the early layers of one frozen language model to the upper layers of another through a single static affine map $z_t = Wx_t + b$. Pairing full affine freedom and strictly causal cross-tokenizer alignment with output-distribution KL distillation unlocks high-fidelity autonomous generation across model families, tokenizers, attention architectures, and scales up to 31B parameters without updating either backbone---overcoming the 0\% collapse of closed-form rigid rotations and showing why prior hidden-state stitches stalled at mid-network cuts and low rank. When distilled solely on general text, SCC generalizes zero-shot across untargeted math, code, languages, and visual inputs encoded by a multimodal donor, and preserves \emph{Plato's Key} zero-shot without swap supervision. Compressing $(W,b)$ end-to-end with no parallel bypass turns SCC into a direct probe of cross-model \textbf{linear communication bandwidth}: even when unconstrained 30B bridges span an effective rank above 3,000, autonomous reading, arithmetic, and competition math repack into a task-stratified few-hundred-dimensional channel exhibiting a recurring depth$\times$rank hourglass. We establish geometrically why this operational communication rank jointly reflects representation structure and frozen-reader decoding capacity, and close by formulating an explicitly open, falsifiable \emph{Rank of the World} conjecture ($r^*(d) = o(d)$ vs.\ $O(1)$) for broader multi-width community testing.
\end{abstract}

\section{Introduction}
The corpus callosum links the two hemispheres of the brain through a single dissectible fiber tract. In large language models, \emph{Plato's Key} \citep{key,keypaper} recently showed that a single linear rotation can swap one entity activation between two frozen networks to redirect single-hop factual recall. That discovery invites a far bolder question: \emph{if one hidden vector can be exchanged across models for entity lookup, what happens when a single static affine map $z_t = Wx_t + b$ transfers every token activation across the entire sequence?} Can one matrix act operationally as a \emph{Synthetic Corpus Callosum} (SCC)---a unidirectional linear bottleneck with no parallel bypass (an operational analogy rather than an anatomical claim; \S\ref{sec:related})---uniting the early layers of one frozen model with the upper layers of another into a standalone reasoner, and what does that working channel reveal about shared representations?

Two lines of interpretability research stop just short of this test. Microscopic mechanistic interpretability---from end-to-end sparse autoencoders \citep{sae,braun} to transcoders and attribution graphs \citep{dunefsky,ameisen}---has achieved major advances in mapping human-readable atomic features and local circuits inside a model, yet these dictionary tools assume a sparse atomic basis, typically rely on residual error nodes to preserve exact outputs, and evaluate mainly on single-step or teacher-forced passes. Meanwhile, tests of the Platonic Representation Hypothesis (PRH) \citep{huh} depend largely on passive similarity metrics \citep{korn} (which can be confounded by network scale or collapse to coarse local neighborhoods \citep{groger,koepke}), single-position swaps \citep{key,keypaper}, or decoder stitches evaluated on supplied text and multiple-choice selection \citep{lenc,bansal,stitchllm,nina,translatent}, whereas prior attempts at free cross-model generation degrade sharply below their donors \citep{frankenstein}. Sustaining closed-loop autoregressive generation is a qualitatively harsher test: every generated token feeds back into the donor, so small interface errors rapidly compound into collapse.

We show that high-fidelity autonomous generation across frozen models is achievable with SCC using a single static affine map $z_t = Wx_t + b$---across distinct families, tokenizers, attention architectures, and scales up to 31B parameters. Two practical ingredients make the bridge reliable across long reasoning chains. First, strictly causal cross-tokenizer alignment and full affine freedom prevent future-byte leakage and avoid the 0\% collapse of closed-form rigid rotations (echoing next-token prediction's $GL(k)$ symmetry \citep{balestriero}). Second, while well-calibrated ridge or hidden-state MSE can already yield working bridges (especially at shallow cuts), supervising $(W,b)$ via full-vocabulary forward KL through the frozen reader focuses capacity on output-sensitive directions \citep{csiszarik,tunedlens,braun,park}, explaining why earlier hidden-state stitches struggled at mid-network cuts and low rank.

Once SCC sustains autonomous generation with no dictionary prior and no residual error-node bypass, it serves directly as a \emph{dictionary-agnostic macroscopic causal bottleneck}: rather than labeling individual atomic features, it probes basis-invariant subspace geometry, task-stratified communication bandwidth, and whether independently trained models share a mutually executable Platonic representation under live multi-step dynamics. We make three core contributions:
\begin{enumerate}
\item \textbf{Single-matrix autonomous cross-model relays up to 31B scale (\S\ref{sec:relay}).} SCC bridges completely frozen models across families, tokenizers, and attention architectures into standalone generators using one static affine map and strictly causal cross-tokenizer alignment, diagnosing why earlier closed-form and hidden-state stitches stalled on multi-step generation.
\item \textbf{Cross-domain computational compatibility and boundaries beyond Plato's Key (\S\ref{sec:platonic}).} Distilled solely on general prose, SCC generalizes zero-shot across untargeted math, code, languages, and multimodal donor streams (even into a blind text-only reader) and recovers \emph{Plato's Key} zero-shot without swap supervision---showing that local equivalence on single-position swaps does not predict closed-loop generative compatibility, while cleanly delineating computational compatibility from strict representational equivalence \citep{balogh,smith2025}.
\item \textbf{Cross-model linear communication bandwidth and the open \emph{Rank of the World} conjecture (\S\ref{sec:subspaces}).} Compressing $(W,b)$ end-to-end with no parallel bypass uncovers a task-stratified bandwidth ladder, active subspace repacking far below the unconstrained bridge's effective rank, and a recurring depth$\times$rank hourglass---establishing a rigorous geometric account of communication rank and motivating an explicitly open, falsifiable \emph{Rank of the World} conjecture for multi-width community testing.
\end{enumerate}

\section{Related work}\label{sec:related}
\paragraph{Representations within and across models.}
Microscopic mechanistic interpretability has progressed from circuit discovery and sparse autoencoders \citep{ioi,sae,tunedlens} to end-to-end dictionary learning, transcoders, and attribution graphs \citep{braun,dunefsky,ameisen}, alongside formal analyses showing that output-induced causal geometry diverges from raw Euclidean inner products \citep{park}. Across models, representation comparison relies primarily on geometric similarity metrics \citep{korn,csiszarik}, sparse-dictionary alignment linking the PRH to linear structure \citep{huh,bangachev}, or spectral conditions characterizing when views converge to shared versus view-induced kernels \citep{balestriero}, while recent critiques highlight scale-confounded metrics and persistent cross-modal misalignment \citep{groger,koepke,gideoni}. Operating at a complementary \emph{macroscopic} level, SCC preserves the downstream-supervision principle of functional interpretability \citep{csiszarik,tunedlens,braun} while removing dictionary priors and residual error-node bypasses to probe latent geometry under live closed-loop generation.

\paragraph{Model stitching inside the decoder.}
Model stitching connects lower blocks of one network to upper blocks of another \citep{lenc,bansal,hernandez}. Optimizing a frozen-suffix downstream objective rather than local activation MSE has clear precedents in single-step vision stitching \citep{csiszarik}, intra-model probing \citep{tunedlens}, and end-to-end dictionary learning \citep{braun}, whereas feature $\ell_2$ matching against a frozen teacher head succeeds in standard distillation only because the full student encoder remains trainable \citep{simkd}. Recent cross-model LLM stitches have nonetheless reverted to closed-form MSE, ridge, or Procrustes alignment \citep{chenstitch,nina,translatent,vent,frankenstein} or hard-label cross-entropy \citep{stitchllm}, evaluating mainly on supplied text, perplexity, or answer selection (with concurrent ridge chains falling below individual donors on multiple-choice accuracy without reporting generated-answer benchmarks; \S\ref{app:concurrent}), while theoretical critiques caution that functional stitching success alone can arise from out-of-distribution encodings rather than strict informational equivalence \citep{balogh,smith2025}. Our distinct step is showing that a single static mid-network affine map sustains closed-loop multi-step generation across tokenizers, widths, and 30B architectures, backed by controlled objective attribution (Table~\ref{tab:ninearm}; detailed comparisons with concurrent studies appear in \S\ref{app:concurrent}).

\paragraph{Causal interventions and local readout.}
Patchscopes \citep{patch}, distributed alignment search \citep{das}, and entity-binding studies \citep{feng} probe decodable causal variables inside hidden states; Chen et al.~\citep{chenstitch} transfer probes and SAEs via stitching, and Merullo et al.~\citep{limber} map vision to text linearly. \emph{Plato's Key} \citep{key,keypaper} transfers factual recall at one subject token via a centered scaled rotation. SCC generalizes this single-position map to full-sequence autonomous generation and dissects its communication rank. Unlike measuring fine-tuning intrinsic dimension \citep{intrinsic,lora}, constraining $\mathrm{rank}(W)$ directly bounds the entire input-dependent linear bandwidth between two frozen networks.

\paragraph{Conceptual parallels in systems neuroscience.}
Our title, \emph{Synthetic Corpus Callosum}, is strictly an operational and methodological analogy rather than an anatomical claim: whereas the biological corpus callosum connects homologous hemispheres bidirectionally within one brain, SCC forms a unidirectional feedforward relay between two distinct frozen networks. The analogy draws on split-brain and partial-callosotomy studies \citep{sperry,gazzaniga,funnell}, which isolate or selectively lesion a single mandatory tract to reveal functional segregation across sub-channels. More broadly, our findings echo three themes in systems neuroscience: inter-areal signaling operates through compact linear communication subspaces distinct from raw source variance \citep{semedo}; distinct individuals share linearly alignable low-dimensional latent manifolds \citep{haxby,safaie}; and feedforward bypasses are judged by downstream behavioral restoration \citep{berger}, whereas cross-modal rewiring separates plastic adaptation from pre-aligned substrates \citep{vonmelchner}. Unlike biological circuits that rely on co-developed plasticity, SCC evaluates a strictly frozen, unidirectional feedforward bottleneck.

\section{Joining two language models with one matrix}\label{sec:relay}
We call generation \emph{autonomous} when two frozen model fragments and a single static affine map $(W,b)$ produce every next token solely from the prompt and their own generated outputs, without either intact model supplying or correcting tokens. We evaluate complete generated answers across reading, arithmetic, competition math, code, and instruction following, counting unparseable responses as errors.

\subsection{Interface and causal cross-tokenizer alignment}
SCC joins the early layers of a frozen \emph{donor} model to the upper layers of a frozen \emph{reader} model through a single shared affine layer $z_t = Wx_t + b$. Only the matrix $W$ and bias $b$ are trained; both language models stay completely frozen.

\begin{figure*}[t]
\centering\includegraphics[width=\textwidth]{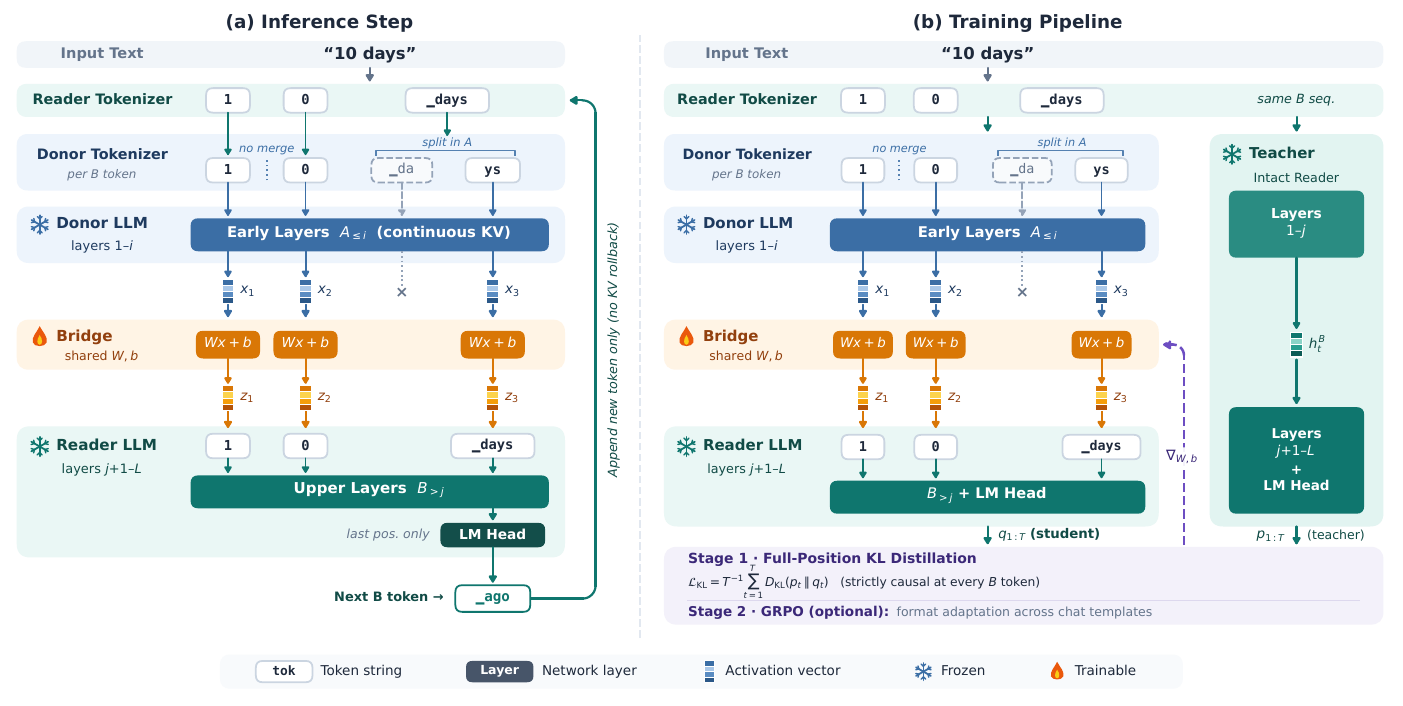}
\caption{\textbf{Cross-model affine relay inference and training.} Schematic denotes donor as $A$ and reader as $B$. (a)~Under piece-by-piece causal alignment (Eq.~\ref{eq:piece}), each reader token is re-tokenized independently by the donor, the frozen donor runs one continuous causal pass, and the static bridge $z_t = Wx_t + b$ maps each group's final state into the frozen reader suffix. (b)~Stage~1 distills $(W,b)$ against the intact reader's next-token distributions $p_t$; optional Stage~2 GRPO adapts formatting across chat templates.}
\label{fig:interface}
\end{figure*}

Externally, the composite model operates entirely in the reader's vocabulary: the reader's tokenizer segments the prompt and produces every generated token. When the two models have different tokenizers, naive alignment---such as letting the donor merge adjacent reader tokens into a single longer token---would leak future bytes during training. We prevent any causal leakage with a simple \textbf{piece-by-piece alignment} rule (Figure~\ref{fig:interface}; formal notation in \S\ref{app:configs}, Eq.~\ref{eq:piece}):
\begin{enumerate}
\item \textbf{Tokenize with the reader first.} The input text is segmented by the reader's tokenizer into reader token strings.
\item \textbf{Re-tokenize each reader token individually for the donor.} Each reader token's raw bytes are passed on their own to the donor's tokenizer (with byte fallback for partial UTF-8 characters), forbidding merges across reader-token boundaries. The resulting donor pieces are concatenated into one continuous donor token sequence.
\item \textbf{Run one unbroken donor pass and keep only each group's final state.} The frozen donor processes the entire piece stream in a single continuous causal pass with standard KV caching. When a reader token splits into multiple donor pieces, intermediate pieces remain inside the donor's KV cache without crossing the bridge, and only the final piece's hidden state $x_t$ is kept.
\item \textbf{Map linearly into the frozen reader suffix.} Each retained donor state passes through $z_t = Wx_t + b$ and enters the frozen reader's upper layers and output head to predict the next reader token.
\end{enumerate}

Figure~\ref{fig:interface} illustrates this on ``\texttt{10 days}''. The reader produces three tokens: \texttt{1}, \texttt{0}, and \texttt{\_days}. Passing each token string separately to the donor keeps \texttt{1} and \texttt{0} unmerged and splits \texttt{\_days} into \texttt{\_da} and \texttt{ys}. The donor runs continuously across all four pieces, discards the intermediate output at \texttt{\_da}, and sends only the three boundary states ($x_1, x_2, x_3$) across $Wx+b$. From the reader's viewpoint, the resulting sequence has the exact same token boundaries as native reader inference, with zero future-byte leakage and zero KV-cache rollback during autoregressive decoding---making every position directly aligned with the intact reader's logits for KL distillation. On native 30B models, this piece-by-piece re-tokenization adds minimal token inflation ($1.00$--$1.06\times$) and shifts native GSM8K/MATH-500 by at most $0.0$--$3.1$~pp (\S\ref{app:recipes}), ruling out tokenizer fragmentation as a primary bottleneck. (In earlier smaller-scale cross-tokenizer runs, we also tested a \emph{prefix retokenization} variant that allows cross-boundary donor merges at each step via KV trimming; see \S\ref{app:configs}, Eq.~\ref{eq:relay}.)

\subsection{Distilling the affine bridge}\label{sec:objective}
Our goal is not to propose a new distillation loss---well-calibrated ridge or hidden-state MSE already yields functional bridges on short-span tasks---but to train a reliable affine relay and diagnose why prior closed-form stitches \citep{chenstitch,nina,translatent,frankenstein} struggled on autonomous multi-step reasoning (full nine-arm ablation in Table~\ref{tab:ninearm}, \S\ref{app:recipes}).

Under identical causal alignment, closed-form rigid rotations (Procrustes, as in single-position swaps) collapse to \textbf{0\%} across generated tasks, echoing next-token prediction's $GL(k)$ rather than $O(k)$ symmetry \citep{balestriero}, while undersampled ridge collapses on arithmetic. With sufficient calibration data, full-rank ridge works well at shallow cuts where the frozen reader retains most of its depth (Figure~\ref{fig:ridge3d}), yet ridge and SGD hidden-state MSE both plateau at mid-network cuts and collapse at low rank. Because both models stay frozen (unlike trainable-student distillation~\citep{simkd}), plain Euclidean matching treats every hidden dimension equally---spending capacity on output-irrelevant variance while letting small errors along output-critical directions compound via exposure bias \citep{park,bengio2015,agarwal2024}. Hard-label cross-entropy (cf.\ StitchLLM~\citep{stitchllm}) likewise hurts arithmetic by distorting activations toward one-hot targets \citep{balogh}.

Building on downstream-objective precedents \citep{csiszarik,tunedlens,braun}, we therefore supervise $(W,b)$ by matching the intact reader's full next-token distribution $p_t$ via forward KL divergence:
\begin{equation}
 \mathcal L_{\rm KL} = \frac{1}{T}\sum_{t=1}^{T}\KL(p_t \Vert q_t),
 \label{eq:kl}
\end{equation}
backpropagating through the frozen reader suffix into $(W,b)$ alone. Because gradients vanish whenever $q_t = p_t$ while backpropagation automatically weights hidden directions by their downstream predictive sensitivity (locally inducing the Gauss--Newton / Fisher metric), output KL preserves calibration and reliably improves mid-layer multi-step reasoning without RL---even though its mapped states sit farther from native reader activations in raw Euclidean cosine similarity than ridge or MSE (Table~\ref{tab:ninearm}, \S\ref{app:recipes}). For chat-template readers, lightweight chat-response KL eliminates premature stopping with zero runtime patching, and candidate cuts are screened by held-out validation KL favoring early-to-mid reader cuts (with token position~0 excluded from unregularized SVD initialization; \S\ref{app:configs}, \S\ref{app:recipes}).

\input{inherit}

\subsection{High-fidelity autonomous generation}\label{sec:gen_results}
\begin{figure*}[t]
\centering\includegraphics[width=\textwidth]{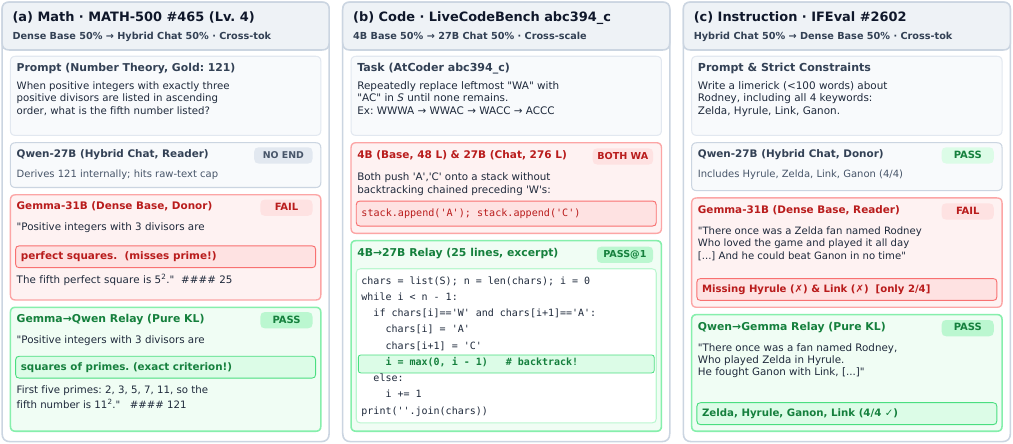}
\caption{\textbf{Qualitative autonomous generation across three pure-KL relays.} Each panel illustrates a distinct cross-architecture, cross-tokenizer, or cross-scale pairing (header bars give endpoints and cut depths) under its benchmark protocol. Rather than claiming relays outperform intact models overall (Table~\ref{tab:inherit}), these cases show that a single static affine channel sustains multi-step reasoning, algorithmic coding, and strict constraint following.}
\label{fig:racquets}
\end{figure*}

Table~\ref{tab:inherit} reports our flagship 30B cross-family and cross-scale pure-KL relays, while Table~\ref{tab:inherit_small} (\S\ref{app:archive}) extends evaluation to smaller cross-family and within-family pairings---Llawen (Llama-3.2-3B$\to$Qwen3.5-4B) and Qwenlet (Qwen3-8B$\to$4B) \citep{llama,qwen}---with full recipes in Table~\ref{tab:configs} and \S\ref{app:data}. Three conclusions stand out:

\begin{itemize}
\item \textbf{Flagship 30B cross-family generation.} Joining dense Gemma-4-31B (Base) to hybrid-attention Qwen3.8-27B (Chat) through one static affine map with zero RL preserves strong donor performance across generated reading, arithmetic, and competition math (Table~\ref{tab:inherit}, top) and matches native Gemma on single-order and 4-order GPQA Diamond, while the reverse hybrid$\to$dense relay also sustains coherent reading and math under the same plain-text protocol.
\item \textbf{Cross-scale computation rescue under matched prompting.} Under matched non-thinking chat prompts (Table~\ref{tab:inherit}, bottom), a pure response-KL 4B$\to$27B relay surpasses its 4B donor on arithmetic (93.8\% vs.\ 87.3\% GSM8K) and LiveCodeBench (31.3\% vs.\ 21.9\%) while closely tracking native 4B on MATH-500, rescuing over 82\% of arithmetic items and 58\% of MATH-500 items where native 4B fails and native 27B succeeds; in the reverse direction, 27B$\to$4B recovers native 4B parity once evaluated under plain-text prompts matching the base 4B reader (\S\ref{app:recipes}).
\item \textbf{Generality across families, architectures, and tasks.} Across smaller pairings (Table~\ref{tab:inherit_small}), within-family pure-KL transfer matches both native endpoints, and cross-family Llawen moves from 0\% under rigid rotations to strong autonomous reading and arithmetic. Figure~\ref{fig:racquets} illustrates this generative fidelity live across three distinct pure-KL relays: multi-step number theory, algorithmic code with backtracking, and multi-constraint instruction following.
\end{itemize}

\input{exchange}
\input{rank}
\begingroup\raggedright\bibliographystyle{unsrtnat}
\bibliography{sources}\endgroup
\clearpage
\appendix
\input{archive}

\input{data}
\input{evidence}
\input{vision}

\input{supplement}

\input{tables}
\end{document}

%% file: inherit.tex
\begin{table*}[t]
\caption{\textbf{Primary pure-KL cross-model relays and frontier benchmarks (accuracy, \%).} \textbf{Top:} Full-benchmark base raw-text suite on 30B cross-family dense$\leftrightarrow$hybrid relays (zero RL; low-rank Tables~\ref{tab:reembed_small} and~\ref{tab:ridge30b} evaluate Gemma$\to$27B under a unified 2-shot $n=256$ protocol, scoring 89.5\% GSM8K / 39.5\% MATH-500). \textbf{Bottom left:} Matched non-thinking chat protocol for 4B$\leftrightarrow$27B on math, LiveCodeBench (LCB), and prompt-strict IFEval. \textbf{Bottom right:} GPQA Diamond single-order, 4-order mean, and all-4 identical-choice consistency (BF16 vLLM raw-text likelihood). Smaller 3B--8B relays appear in Table~\ref{tab:inherit_small} (\S\ref{app:archive}); full setups in Table~\ref{tab:configs} and \S\ref{app:data}.}
\label{tab:inherit}
\centering\footnotesize\setlength{\tabcolsep}{3.2pt}
\begin{tabular*}{\textwidth}{@{\extracolsep{\fill}}lrrrrrrrr@{}}
\toprule
&\multicolumn{4}{c}{Scoring \& prediction}&\multicolumn{4}{c}{Generated answers}\\
\cmidrule(lr){2-5}\cmidrule(lr){6-9}
Base-protocol system (30B cross-family, pure KL) & ARC & Hella & Wino & LAMB. & SQuAD & GSM8K & SVAMP & MATH\\
\midrule
Gemma-4-31B (Base, native) & 69.3 & 85.6 & 79.6 & 78.2 & 84.8 & 87.3 & 85.1 & 41.2\\
\textbf{Gemma-4-31B $\to$ Qwen3.8-27B} ($30\to32$, KL) & \textbf{60.1} & 80.8 & 74.3 & 69.8 & \textbf{80.8} & \textbf{82.0} & \textbf{82.8} & \textbf{37.8}\\
Qwen3.8-27B $\to$ Gemma-4-31B ($32\to30$, KL) & 54.7 & 80.1 & 72.4 & 63.9 & 74.2 & 58.2 & 61.4 & 15.6\\
\bottomrule
\end{tabular*}
\par\medskip
\begin{minipage}[t]{0.60\textwidth}
\centering\footnotesize\setlength{\tabcolsep}{2.2pt}
\begin{tabular*}{\linewidth}{@{\extracolsep{\fill}}lrrrrr@{}}
\toprule
Chat math, code \& instr.\ (KL) & GSM & SVAMP & MATH & LCB & IFEval\\
\midrule
Qwen3.5-4B (Base) & 87.3 & 88.1 & 77.0 & 21.9 & --\\
Qwen3.8-27B (Chat) & 97.0 & 95.5 & 84.8 & 51.6 & 83.2\\
\textbf{4B $\to$ 27B} ($16\to32$, response-KL) & \textbf{93.8} & \textbf{94.1} & \textbf{75.8} & \textbf{31.3} & \textbf{59.3}\\
27B $\to$ 4B ($32\to16$, base KL) & 50.6 & 64.3 & 36.6 & -- & --\\
\bottomrule
\end{tabular*}
\end{minipage}\hfill
\begin{minipage}[t]{0.37\textwidth}
\centering\footnotesize\setlength{\tabcolsep}{2.2pt}
\begin{tabular*}{\linewidth}{@{\extracolsep{\fill}}lrrr@{}}
\toprule
GPQA Diamond (30B) & 1-O & 4-O & Cons.\\
\midrule
Gemma-4-31B  & 42.9 & 38.8 & 19.7\\
Qwen3.8-27B  & 44.4 & 47.1 & 33.3\\
\textbf{Gemma-4 $\to$ 27B (KL)} & \textbf{42.9} & \textbf{38.4} & 14.1\\
27B $\to$ Gemma-4 (KL) & 36.9 & 36.1 & 10.6\\
\bottomrule
\end{tabular*}
\end{minipage}
\end{table*}

%% file: exchange.tex
\section{Cross-domain generalization, Plato's Key, and representational scope}\label{sec:platonic}
Does a single static affine map distilled on ordinary prose merely fit narrow in-domain transition statistics, or does it generalize across domains, languages, and local factual interventions? Here \emph{zero-shot} denotes the absence of task-specific or target-language supervision during bridge distillation (general web prose may still contain incidental non-target text). Testing zero-shot transfer across untargeted languages and multimodal donor streams (\S\ref{sec:zero_transfer}), alongside single-position factual swaps (\S\ref{sec:key}), probes how far affine computational compatibility extends and where its representational boundaries lie (\S\ref{sec:prh_discussion}).

\subsection{Zero-shot transfer across languages and modalities}\label{sec:zero_transfer}
We test whether a fixed affine bridge trained solely on general text carries semantic evidence across languages and visual inputs it was never trained to align (Table~\ref{tab:transfer}).

\paragraph{Untargeted languages.}
On aligned Global-MMLU questions across four languages \citep{globalmmlu}, Llawen---distilled on an English--Chinese mixture---retains clear zero-shot transfer in untargeted Spanish and outperforms question-removal and wrong-question controls across all four languages, though low-resource Swahili remains weak.

\paragraph{Visual inputs, including into a blind text-only reader.}
Bridges trained \emph{exclusively on text} also transfer visual evidence zero-shot across three settings under strict \emph{complementary-pair accuracy} (both images in a matched pair must be answered correctly, forcing constant language priors and swapped-image controls to 0.0\%; Table~\ref{tab:transfer}, bottom): within a VLM family (Qwen3.5-2B$\to$0.8B), across 30B VLM families once unseen chat tags are stripped (Gemma-4-31B$\to$Qwen3.8-27B, stronger on binding and VQA than counting), and from a multimodal donor into a blind text-only reader with \emph{no vision encoder} (Qwen3.5-4B$\to$SmolLM3-3B, strong on color binding and VQA v2 while dropping on counting). Because each multimodal donor has already projected image tokens into its mid-layer language residual stream prior to the cut, these results establish out-of-distribution generalization of a text-trained affine bridge rather than independent unimodal vision--language convergence (\S\ref{app:vision}, \S\ref{app:boundaries}).

\begin{table}[t]
\caption{\textbf{Zero-shot transfer across languages and vision (accuracy, \%).} \textbf{Top:} Global-MMLU across four languages (`No Q' removes and `Wrong Q' replaces the question). \textbf{Bottom:} Complementary-pair accuracy on images using bridges trained \emph{solely on text} (both paired images must be answered correctly; swapped-image paired accuracy is \textbf{0.0\%} across all cross-family tasks; single-image scores and details in \S\ref{app:vision}).}
\label{tab:transfer}
\centering\footnotesize\setlength{\tabcolsep}{2.8pt}
\begin{tabular*}{\linewidth}{@{\extracolsep{\fill}}lrrrrr@{}}
\toprule
Language & Llama & Qwen & Llawen & No Q & Wrong Q\\\midrule
English & 53.5 & 73.0 & 56.9 & 34.7 & 33.1\\
Chinese & 42.4 & 67.4 & 45.7 & 33.6 & 31.5\\
Spanish & 44.8 & 66.6 & 51.3 & 33.8 & 32.8\\
Swahili & 35.0 & 46.6 & 33.9 & 29.2 & 29.9\\
\bottomrule
\end{tabular*}\par\smallskip
\begin{tabular*}{\linewidth}{@{\extracolsep{\fill}}lrrr@{}}
\toprule
Visual system (text-only bridge) & Bind & Count & VQA\\\midrule
Qwen3.5-2B (native) & 100.0 & 91.7 & 83.3\\
Qwen3.5-0.8B (native) & 100.0 & 52.8 & 79.2\\
\textbf{Qwen3.5-2B $\to$ 0.8B} (KL) & \textbf{100.0} & \textbf{91.7} & \textbf{83.3}\\
\midrule
Qwen3.5-4B (VLM donor) & 100.0 & 95.0 & 85.0\\
\textbf{4B $\to$ SmolLM3-3B} (text-only reader) & \textbf{98.6} & 48.3 & \textbf{82.5}\\
\midrule
Gemma-4-31B (native) & 100.0 & 98.3 & 55.0\\
Qwen3.8-27B (native) & 100.0 & 100.0 & 87.5\\
\textbf{Gemma-4-31B $\to$ Qwen3.8-27B} (KL) & \textbf{68.1} & 35.0 & \textbf{62.5}\\
\bottomrule
\end{tabular*}
\end{table}

\subsection{Recovering Plato's Key zero-shot---and where local swaps diverge from rollout}\label{sec:key}
\emph{Plato's Key} \citep{key,keypaper} fits a zero-training, centered scaled rotation $x \mapsto sR(x-\mu_D)+\mu_R$ on paired subject activations and intervenes at a single subject token. Mathematically, this is a restricted single-position special case of SCC ($W=sR$, $b=\mu_R - sR\mu_D$); Cheng et al.~\citep{keypaper} further show that scaled rotations, ridge, MLPs, and KL adapters perform comparably on single-hop factual swaps.

Applying our unmodified generation bridges at \emph{only} the subject's final token on CounterFact \citep{meng} (full-vocabulary argmax) shows that pure next-token distillation preserves this local entity geometry without swap supervision: at 30B cross-family scale, SCC redirects \textbf{42.6\%} of factual exchanges vs.\ \textbf{44.2\%} for a dedicated CounterFact rotation (0.0\% mismatched controls; smaller bridges show similar parity at early reader cuts, though SCC trails dedicated rotations at deeper cut $j=16$; \S\ref{app:key}, Table~\ref{tab:keygrid}). Crucially, contrasting \S\ref{sec:key} with \S\ref{sec:objective} yields a sharp methodological finding: whether driven by full-sequence distribution shift or autoregressive error compounding, \textbf{functional equivalence on single-position swaps does not predict closed-loop generative compatibility}---closed-form rotations and Euclidean regression appear nearly interchangeable with KL on local swaps yet collapse or stall under full-sequence rollout.

\subsection{Representational implications and scope boundaries}\label{sec:prh_discussion}
Debate around the Platonic Representation Hypothesis (PRH) \citep{huh} has highlighted that passive similarity metrics can be confounded by scale or collapse to coarse local neighborhoods \citep{groger,koepke}, while model-stitching critiques prove that \textbf{functional alignment alone does not guarantee strict representational equivalence}---since downstream losses can exploit out-of-distribution encodings or a powerful frozen reader \citep{balogh,smith2025}. Sections~\ref{sec:relay}--\ref{sec:platonic} therefore support three calibrated conclusions while marking clear scientific boundaries:
\begin{enumerate}
\item \textbf{Executable affine compatibility beyond local or output-layer effects.} Sustaining multi-step math, code, untargeted languages, visual QA, and zero-shot entity swaps through one static mid-network matrix rules out passive metric artifacts \citep{groger} and extends cross-model compatibility well upstream of the final output head \citep{vent}.
\item \textbf{General affine ($GL$-type) geometry, not rigid $O(k)$ isomorphism.} Working bridges span unequal widths, require nonzero offsets $b$ (\S\ref{app:key}), fail under closed-form rigid rotations (echoing next-token prediction's $GL(k)$ symmetry \citep{balestriero}), and operate at just 0.61 hidden-state cosine similarity (vs.\ 0.79--0.81 for ridge and MSE; Table~\ref{tab:ninearm})---showing that functional compatibility lives in output-sensitive linear subspaces \citep{park} rather than raw Euclidean coordinates, without requiring strict 1D sparse atomic dictionaries \citep{bangachev,engels}.
\item \textbf{Donor necessity and boundaries separating compatibility from full PRH proof.} Controlled five-arm donor ablations at the 50\% midpoint rule out trivial token re-encoding or reader-only reconstruction \citep{balogh,smith2025}: replacing the contextual pretrained donor with shuffled-history states (intact current token), static Layer-0 embeddings, or randomized blocks collapses closed-loop reasoning to near 0\% (Table~\ref{tab:donor_ablation}). Nevertheless, low raw cosine similarity and multimodal pre-projection still leave open how much transfer reflects shared objective world structure versus a common web-text/next-token-prediction \emph{induced world kernel} \citep{balestriero}; testing pure unimodal vision--language relays \citep{koepke,gideoni} and non-Transformer architectures (\S\ref{app:outlook}) remains an open frontier.
\end{enumerate}
We next turn SCC into a macroscopic probe to measure how low-dimensional this transferable linear communication channel can be compressed.

%% file: rank.tex
\section{Linear communication bandwidth and the Rank of the World}\label{sec:subspaces}
Existing representation-convergence theories leave communication dimensionality unspecified \citep{huh,balestriero}, while single-model analyses show that irreducible nonlinear features can sit linearly embedded inside compact linear subspaces \citep{engels}. Since our directional ablations (\S\ref{app:subspaces}, Figure~\ref{fig:subspace_controls}, Table~\ref{tab:dir64}) already show that SCC is sharply selective---collapsing when 64 aligned directions are removed yet remaining insensitive to energy-matched random deletions---three sharp questions follow: how far can we compress SCC's rank $r$ without losing autonomous reasoning, what does that compact linear channel measure geometrically, and how might it scale as models grow wider?

\begin{figure*}[t]
\centering\includegraphics[width=\textwidth]{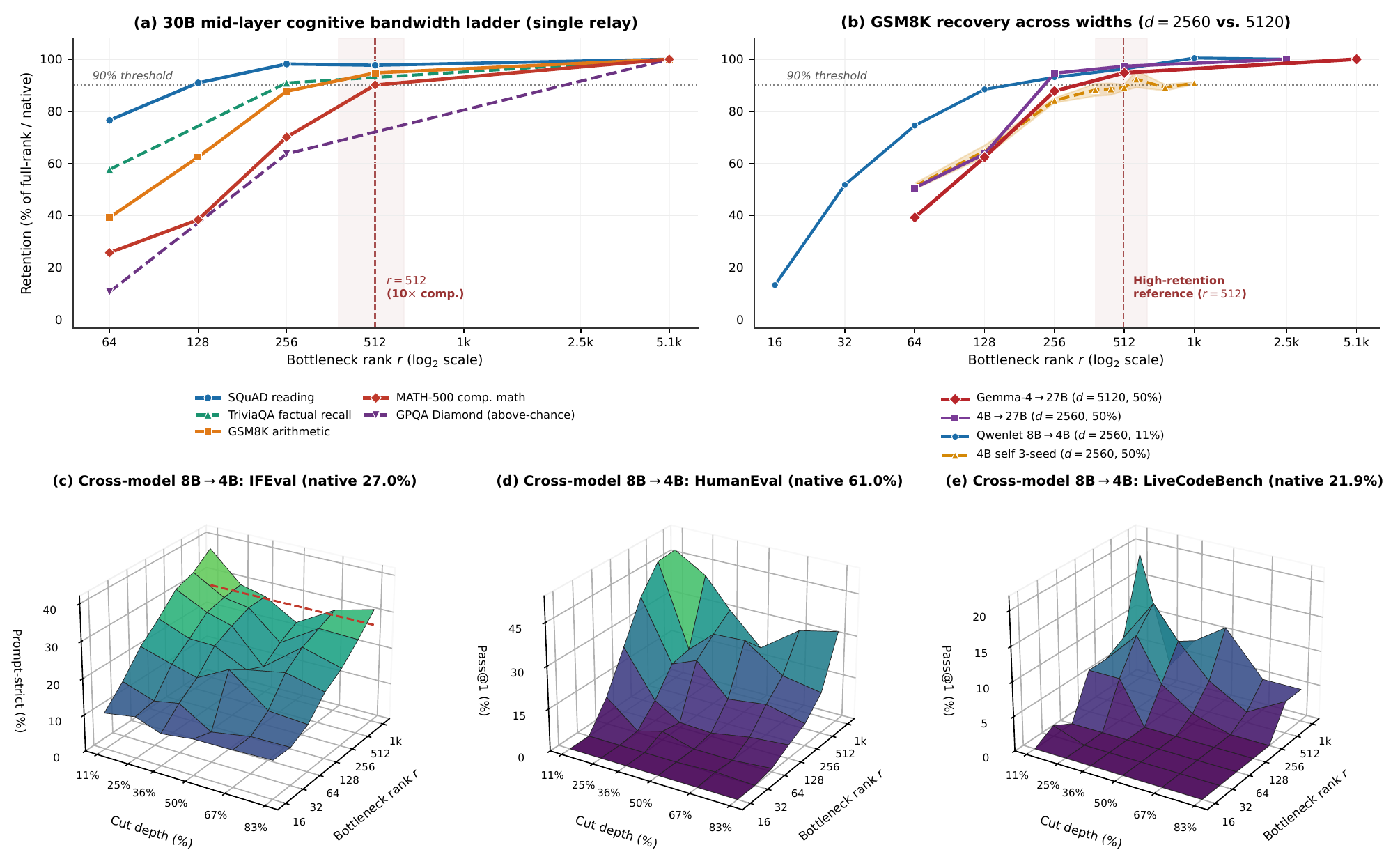}
\caption{\textbf{End-to-end low-rank re-embedding ($z=UVx+b$, pure KL) across tasks, widths, and cross-model depths.} Vertical dashed lines mark $r=512$; dotted lines mark 90\% retention. \textbf{Top (log$_2$ rank, full-rank/native retention \%):}~(a)~\emph{30B mid-layer cognitive bandwidth ladder (single relay):} on Gemma-4-31B$\to$Qwen3.8-27B (50\% cut, pure prose), five capability tiers separate from reading to frontier science, with reading, arithmetic, and competition math reaching $\ge 90\%$ by $r=512$ (TriviaQA and GPQA evaluated at $r\in\{64, 256, 5{,}120\}$; GPQA plotted as above-25\%-chance retention). (b)~\emph{GSM8K recovery across widths ($d=2{,}560$ vs.\ $5{,}120$):} four relays enter high retention between $r=256$ and $512$. \textbf{Bottom:}~(c--e)~\emph{Cross-model \texttt{Qwen3-8B}$\to$\texttt{Qwen3-4B} 42-cell 3D hourglass surfaces} (pure forward KL; red dashed line marks native 4B IFEval 27.0\%). 4B self-relay and 30B ridge surfaces appear in Figures~\ref{fig:self_relay_3d} and~\ref{fig:ridge3d}.}
\label{fig:subspaces}
\end{figure*}

\subsection{Operationalizing cross-model communication bandwidth}\label{sec:rank}
To measure SCC's linear communication bottleneck directly, we factorize the bridge as $W = UV$ ($z_t = UVx_t + b$, bounding $\mathrm{rank}(W)\le r$) and train $(U, V, b)$ end-to-end under pure output KL, warm-started from the trained full-rank parent's truncated SVD (\S\ref{app:rank}). Because there is no parallel residual bypass, every scalar entering the frozen reader crosses this $r$-dimensional channel. Relative to a full-rank parent $(W,b)$ on a task suite $\mathcal C$, let $R_{\mathcal D,\mathcal R}(\tilde W, \tilde b; \mathcal C) = \min_{c\in\mathcal C} \mathrm{Perf}_{c}(\tilde W, \tilde b) / \mathrm{Perf}_{c}(W, b)$ denote joint retention; SCC directly yields an operational achievable upper bound on the minimum joint communication rank at tolerance $\epsilon$:
\begin{equation}
 r_\epsilon^*(\mathcal C, d) = \min\Big\{\mathrm{rank}(\tilde W) : R_{\mathcal D,\mathcal R}(\tilde W, \tilde b; \mathcal C) \ge 1 - \epsilon\Big\}.
 \label{eq:world_rank}
\end{equation}
Sweeping $r$ across tasks, widths, and depths (Figure~\ref{fig:subspaces}, Table~\ref{tab:reembed_small}) establishes three empirical laws:
\begin{itemize}
\item \textbf{Task-stratified bandwidth ladder (Figure~\ref{fig:subspaces}a).} On a single 30B mid-layer bridge, capabilities separate cleanly in rank demand---$\text{reading} < \text{factual recall} < \text{arithmetic} < \text{competition math} < \text{frontier science}$ (with mid-layer executable coding demanding wider channels; Table~\ref{tab:code_tomo}). Reading, arithmetic, and competition math simultaneously reach roughly 90\%--98\% retention by $r=512$, showing that communication rank probes task computational complexity rather than flat compression.
\item \textbf{Active subspace repacking, not trivial spectral decay (Figure~\ref{fig:subspaces}b, Figure~\ref{fig:objective_init}b).} Unconstrained 30B bridges are not naturally low-rank: full-rank Pure-KL $W$ spans an effective rank of 3,004 (top 512 singular values capture only 74.8\% of spectral energy), and post-hoc SVD or Fisher truncation requires an order of magnitude more dimensions (\S\ref{app:rank}). Warm-started end-to-end KL re-embedding actively concentrates output-potent computation into a few hundred dimensions---entering high GSM8K retention between $r=256$ and $512$ across tested widths ($d=2{,}560$ and $5{,}120$), replicating tightly across three seeds and training window lengths $T\in\{256, 512, 1{,}024\}$ (Figure~\ref{fig:code_controls}a), and retaining 93--97\% of long-chain HumanEval and LiveCodeBench accuracy at $r=512$ on a 30B MoE reasoning model (\S\ref{app:rank}).
\item \textbf{Recurring depth$\times$rank hourglass (Figure~\ref{fig:subspaces}c--e, Figure~\ref{fig:self_relay_3d}).} Complete 42-cell tomography on both cross-model relays and single-model self-relays forms a mid-network hourglass---narrower at shallow and late cuts, widest at 50\%--67\% depth where semantic untangling peaks \citep{valeriani} and neither frozen half retains overwhelming nonlinear depth (contrasting with 30B closed-form ridge tomography in Figure~\ref{fig:ridge3d}).
\end{itemize}

\subsection{Geometric anatomy: communication rank versus intrinsic dimension}\label{sec:reembed}
\paragraph{Quotient-space affine isomorphism and superposition headroom.}
By linear algebra, $W = UV$ induces a basis-invariant affine isomorphism between the donor's output-potent quotient space $\mathbb R^{d_D}/\ker V$ and the reader's communication subspace $b + \mathrm{im}\,U$. Rather than storing static facts (which reside in the frozen weights), this compact channel carries per-token predictive working memory, entity pointers, and linearly embedded nonlinear manifolds packed in superposition \citep{psr,elhage,engels}. Crucially, $r$ measures \emph{instantaneous per-token cross-sectional bandwidth}: over a reasoning rollout of length $T$, the reader's upper self-attention aggregates $O(r\cdot T)$ scalar coordinates across steps. Expanding a model's hidden width $d \gg r$ therefore primarily buys \emph{model-private superposition headroom and internal scratchpad space}---corroborated by projecting intact native 27B mid-layer activations onto the 4B$\to$27B bridge column space and discarding half its dimensions with zero MATH-500 loss (\S\ref{app:subspaces}).

\paragraph{Why communication rank $\neq$ intrinsic manifold dimension.}
Minimal affine communication rank is strictly distinct from a manifold's local intrinsic dimension, topological embedding dimension, or affine hull. Consider a 1-D world parameterized by a circle angle $\theta \in S^1$ whose donor stacks 256 Fourier harmonics, $x(\theta) = (\cos k\theta, \sin k\theta)_{k=1}^{256} \in \mathbb R^{512}$ (full proof in \S\ref{app:world_rank}). Although the world has intrinsic dimension~1 and embeds topologically in $\mathbb R^2$, Fourier orthogonality yields $\operatorname{Cov}(x) = \frac{1}{2}I_{512}$: a frozen linear reader strictly requires exact affine rank $r = 512$ (and $r \ge 461$ under 10\% relative error), whereas a frozen nonlinear reader reconstructing harmonics via $(\cos\theta + i\sin\theta)^k$ achieves the exact same distribution at $r = 2$ (while $r=1$ is impossible since no continuous map $S^1\to\mathbb R$ is injective). Zero-padding both models to arbitrary width $d$ leaves both ranks strictly invariant to $d$. Minimal communication rank is therefore rigorously a \textbf{joint invariant of representation geometry and frozen-reader decoding capacity}---and precisely because it is basis-invariant, dictionary-free, and bypass-free, it turns abstract PRH debates into a concrete, falsifiable observable.

\subsection{Open horizon: towards the Rank of the World conjecture}\label{sec:horizon}
Our initial upper bounds---entering high reading and math retention near a few hundred dimensions even as ambient width doubles from $d=2{,}560$ to $5{,}120$---raise a broader scaling question: as language models widen from thousands to tens of thousands of dimensions, does their cross-model linear communication core grow proportionally with width, or decouple from parameter scaling laws? We formalize this question as an explicitly open, falsifiable \textbf{Rank of the World conjecture} in three strictly nested asymptotic tiers:
\begin{equation}
\begin{aligned}
\text{Level~1:}\quad & r_\epsilon^*(\mathcal C, d) = o(d),\\
\text{Level~2:}\quad & r_\epsilon^*(\mathcal C, d) = O(1),\\
\text{Level~3:}\quad & r_\epsilon^*(\mathcal C, d) \to r_{\mathrm{world}}(\mathcal C).
\end{aligned}
\label{eq:world_rank_tiers}
\end{equation}
\textbf{Level~1} (sublinear scaling) posits that the transferable core shrinks as a vanishing fraction of hidden width ($r_\epsilon^*/d \to 0$). \textbf{Level~2} (width-bounded functional rank) posits that communication rank saturates toward a finite task-dependent scale decoupled from parameter scaling laws. \textbf{Level~3} (world-structure scaling) posits that this limiting scale tracks the recoverable relational complexity of the underlying world rather than surface rendering, next-token-prediction \emph{induced world kernels} \citep{balestriero}, or reader idiosyncrasies.

\paragraph{Falsification frontier.}
We pose this conjecture strictly as an open research horizon rather than an established law. Measured $r_\epsilon^*$ provides a protocol-dependent upper bound shaped by optimization and initialization, and our primary cross-family sweeps currently span only two bottleneck widths ($d=2{,}560$ and $5{,}120$) that share a common 27B reader suffix. Establishing or falsifying Levels~1--3 invites community experiments across independent multi-reader, multi-width grids, harder long-horizon reasoning suites, and controlled synthetic worlds with known latent relational complexity (\S\ref{app:world_rank}; \citep{shai}).

\section{Conclusion}\label{sec:conclusion}
We have introduced \emph{Synthetic Corpus Callosum} (SCC), a single static affine map $z_t = Wx_t + b$ that joins completely frozen language models---across families, tokenizers, attention architectures, and scales up to 31B parameters---into standalone autoregressive reasoners. Our work separates cleanly into two empirical foundations and one open theoretical horizon: (i)~full affine freedom, strictly causal cross-tokenizer alignment, and output-distribution KL unlock high-fidelity cross-model generation and zero-shot cross-domain transfer where single-position rotations fail; (ii)~end-to-end no-bypass compression establishes cross-model linear communication bandwidth as a sharp macroscopic probe---revealing a task-stratified bandwidth ladder, active repacking far below full-rank effective rank, a recurring depth$\times$rank hourglass, and a rigorous geometric distinction from intrinsic dimension; and (iii)~these measurements motivate our explicitly open, falsifiable \emph{Rank of the World} conjecture ($o(d) \supset O(1) \supset r_{\mathrm{world}}$) for broader multi-width, multi-reader community testing.

\paragraph{Scope and limitations.}
Extending 30B relays to additional unseen families, non-Transformer architectures, and unconstrained long-form writing remains open (\S\ref{app:frontier}). Scope-wise, a dense matrix $W$ does not label individual atomic features or circuits; rather, it serves as a complementary macroscopic instrument upstream of microscopic interpretability, isolating compact, output-potent subspaces within which sparse autoencoders, transcoders, or attribution graphs \citep{braun,dunefsky,ameisen} can be targeted without spending capacity on output-insensitive variance (broader outlook in \S\ref{app:boundaries}).

%% file: archive.tex
\section{Open-source release}\label{app:release}
We provide bridge checkpoints, training and inference code, and data reconstruction tools at \url{https://github.com/Greek-Guardian/Kadllm}.

\section{Construction and objective diagnostics}
This appendix consolidates model and alignment specifications (\S\ref{app:configs}) and quantitative objective and chat-adaptation diagnostics complementing \S\ref{sec:objective}--\S\ref{sec:gen_results} (\S\ref{app:recipes}). Complete raw tables appear in \S\ref{app:tables}.

\subsection{Model specifications and alignment notation}\label{app:configs}
Eight directed relays spanning 0.8B to 31B parameters across dense and hybrid architectures share the same single-matrix affine interface; Table~\ref{tab:configs} (\S\ref{app:tables}) lists all frozen endpoints, cuts, and training recipes. When computing unregularized orthogonal or SVD calibration moments, we exclude token position~0 to prevent extreme first-token activation outliers from collapsing the initial singular spectrum (keeping BOS unchanged during training and inference; L2-regularized ridge is largely insensitive to position~0, \S\ref{app:recipes}). Training mixtures and evaluation protocols appear in \S\ref{app:data}.

\paragraph{Formal cross-tokenizer alignment notation.}
Let $\mathcal D_{\le i}$ and $\mathcal R_{>j}$ denote the frozen donor prefix (blocks $1\dots i$) and reader suffix (blocks $j{+}1\dots L$), with tokenizers $\tau_D, \tau_R$. Given reader tokens $r_1,\dots,r_T$ with raw UTF-8 byte strings $s_1,\dots,s_T$, our primary \emph{piece-by-piece causal alignment} tokenizes each $s_t$ independently via $u_t = \tau_D(s_t)$ (with byte fallback), concatenates $U = u_1 \Vert \cdots \Vert u_T$, and extracts each group's final state:
\begin{equation}
 k_t = \sum_{\ell=1}^{t}|u_\ell|, \qquad x_t = \mathcal D_{\le i}(U)_{k_t}.
 \label{eq:piece}
\end{equation}
Our earlier smaller-scale \emph{causal prefix retokenization} preserves native donor BPE merges on every visible prefix via
\begin{equation}
 U_t = \tau_D(s_1\Vert\cdots\Vert s_t), \qquad x_t = \mathcal D_{\le i}(U_t)_{|U_t|},
 \label{eq:relay}
\end{equation}
using a tree mask on diverging branches during training and donor KV trimming upon cross-boundary merges during decoding. In both modes, $z_t = Wx_t + b$ feeds into $\mathcal R_{>j}$ to produce $q_t = \operatorname{softmax}(\mathcal R_{>j}(z_{1:t})_t)$.

\subsection{Objective diagnostics, chat adaptation, and computation rescue}\label{app:recipes}
\begin{figure*}[t]
\centering\includegraphics[width=\textwidth]{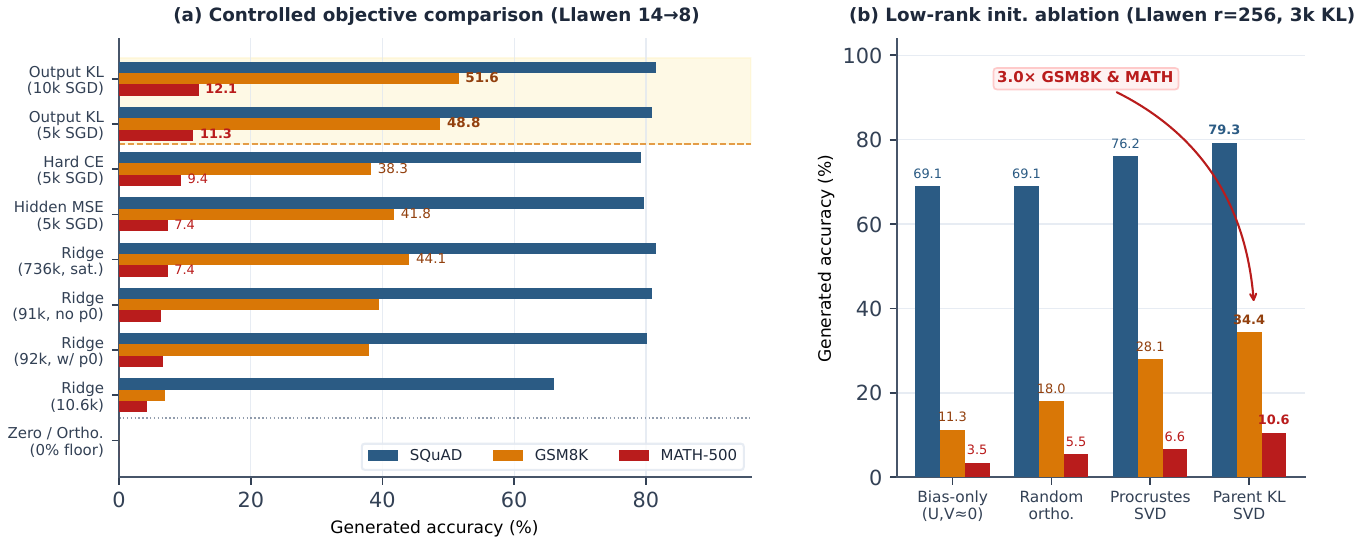}
\caption{\textbf{Controlled objective comparison and low-rank initialization ablation on Llawen ($14\to8$).} (a)~Nine-arm objective sweep under identical Eq.~\ref{eq:piece} alignment and clean answer extraction (raw values in Table~\ref{tab:ninearm}): rigid rotation stays at 0\%, saturated 736k ridge matches the 655M-token SGD-MSE ceiling, hard-label CE hurts GSM8K, and output forward KL breaks past both ceilings with zero RL. (b)~Four-arm initialization sweep at $r=256$ (3k KL steps, $n=256$): warm-starting $UV$ from the trained full-rank KL parent's SVD delivers a $3.0\times$ gain on GSM8K and MATH-500 over bias-only initialization.}
\label{fig:objective_init}
\end{figure*}

\paragraph{Controlled objective comparison and hidden-state geometry (Figure~\ref{fig:objective_init}a, Table~\ref{tab:ninearm}).}
All nine Llawen ($14\to8$) arms share identical Eq.~\ref{eq:piece} alignment and clean answer extraction (\S\ref{app:data}); SGD arms train from the same position-0-excluded initialization. Under identical alignment, closed-form rigid rotation stays at 0\%, undersampled ridge collapses on arithmetic, and saturated ridge (736k pairs) matches SGD hidden-state MSE on multi-step math (44.1\% / 7.4\% vs.\ 41.8\% / 7.4\%). Supervising $(W,b)$ via forward output KL locally induces the Gauss--Newton / Fisher pullback metric $J_{\mathcal R_{>j}}^\top F_{\text{out}} J_{\mathcal R_{>j}}$ and lifts accuracy to 48.8\% GSM8K / 11.3\% MATH-500 at 5k steps and \textbf{51.6\% / 12.1\%} at 10k steps with zero RL. Direct hidden-state geometry on held-out tokens (Table~\ref{tab:ninearm}) confirms the pullback mechanism: output KL sits farther from native reader activations (mean cosine 0.606, relative $\ell_2$ 0.799) than ridge (0.805 / 0.583) or hidden MSE (0.794 / 0.599), yet delivers stronger closed-loop reasoning.

\paragraph{Donor necessity ablation (Table~\ref{tab:donor_ablation}).}
Contextualized multi-layer donor computation---not current-token re-encoding or random hashing into a strong frozen reader---is strictly required for closed-loop reasoning. At the 50\% midpoint of Qwen3-4B-Base ($l=18$, $d=2{,}560$, full-rank $2{,}560\times 2{,}560$ bridge, 1,000 pure forward-KL steps, unified $n=256$ evaluation), an intact pretrained donor reaches 0.0023 validation KL and 79.7\% SQuAD / 81.3\% GSM8K / 35.6\% MATH-500. Shuffling the donor's historical context while preserving the current token inflates validation KL $357\times$ (0.821) and collapses accuracy to 6.3\% / 1.2\% / 1.6\%; feeding static Layer-0 embeddings inflates KL $614\times$ (1.413) and drops accuracy to 0.4\% / 0.0\% / 1.2\%; and randomizing donor blocks (with or without pretrained embeddings) inflates KL $1{,}700$--$2{,}145\times$ with 0.0\% across all tasks.

\paragraph{Piece-by-piece tokenizer fragmentation self-control.}
Piece-by-piece re-tokenization (Eq.~\ref{eq:piece}) introduces minimal native overhead and does not explain cross-family directional asymmetry. Re-tokenizing native 30B inputs through the partner vocabulary via Eq.~\ref{eq:piece} ($n=256$, \texttt{math\_verify}) yields only $1.00\times$ token inflation on digits and code and $1.04$--$1.06\times$ on CJK and Latin prose. On Gemma-4-31B (Base), fragmentation shifts GSM8K by $-0.39$~pp (84.0\%$\to$83.6\%), MATH-500 by $0.00$~pp (49.2\%$\to$49.2\%), and SQuAD by $-4.30$~pp (86.7\%$\to$82.4\%); on raw-text Qwen3.8-27B, it shifts GSM8K by $-2.74$~pp (68.4\%$\to$65.6\%) and MATH-500 by $-3.13$~pp (35.2\%$\to$32.0\%).

\paragraph{Chat adaptation and cross-scale rescue (4B$\leftrightarrow$27B).}
Three diagnostics explain the cross-scale chat results in Table~\ref{tab:inherit} (bottom). First, lightweight chat-response KL eliminates premature stopping across the prompt--answer boundary without runtime patching, lifting 4B$\to$27B from 0.0\% (raw base KL) to \textbf{93.8\% GSM8K / 94.1\% SVAMP / 75.8\% MATH-500}. Second, item-level pairing shows that when native 4B fails and native 27B succeeds, 4B$\to$27B rescues \textbf{82.7\%} of GSM8K, \textbf{82.9\%} of SVAMP, and \textbf{58.5\%} of MATH-500 items while losing only 2.7\% / 1.9\% / 10.8\% when both native endpoints succeed. Third, in the reverse 27B$\to$4B direction, chat prompting triggers base-reader EOS truncation; under plain-text 4-shot prompts matching the base 4B reader, 27B$\to$4B reaches \textbf{77.7\% / 82.8\% / 44.9\%}---within 2~pp of native 4B-Base (78.2\% / 84.1\% / 43.4\%).

%% file: data.tex
\section{Training data and evaluation protocol}\label{app:data}

\subsection{Training data}
Both language models stay strictly frozen throughout training: on each prefix, the intact reader provides its full next-token distribution and only the affine bridge $(W,b)$ is updated under forward KL (Eq.~\ref{eq:kl}). Primary relays distill on a balanced Chinese--English general-text mixture (Table~\ref{tab:corpus}, \S\ref{app:tables}), drawing 256 windows of 512 reader tokens per step without supervised training on ARC, GSM8K, or SQuAD. For chat-template readers (e.g., 4B$\to$27B), lightweight chat-response continuation KL prevents early stopping across the prompt--answer boundary. Exact data-reconstruction hashes and scripts are included in the open-source release (\S\ref{app:release}).

\subsection{Evaluation protocol}
We separate supplied-text scoring (ARC-Challenge \citep{arc}, HellaSwag \citep{hella}, WinoGrande \citep{wino}, LAMBADA \citep{lambada}, and 4-order GPQA Diamond) from strict autonomous generation (SQuAD \citep{squad}, GSM8K \citep{gsm}, SVAMP \citep{svamp}, MATH-500 \citep{math} graded via \texttt{math\_verify} v0.8.0, HumanEval, LiveCodeBench v6 stdin, and IFEval). All generation runs use greedy decoding and fixed answer extraction where missing or unparseable outputs count as errors. Controlled objective, low-rank, and depth$\times$rank sweeps use identical paired few-shot evaluation slices ($n=256$ deduplicated reading/math items with zero prompt overlap; full 164 HumanEval, 64 LiveCodeBench, and 541 IFEval problems). Every incremental dual-side KV cache passes a cold-recompute verification gate (verified up to $L=4{,}096$ on 30B cross-family relays with zero token divergence and $\max|\Delta\log p| \le 7.2\times 10^{-4}$).

%% file: evidence.tex
\section{Subspace dissection, low-rank re-embedding, and formal conjecture}
This appendix provides the quantitative backing for Section~\ref{sec:subspaces}, organized around three questions: (i)~how sharply directional causality is structured inside an unconstrained bridge (\S\ref{app:subspaces}), (ii)~how end-to-end low-rank compression behaves across tasks, seeds, window lengths, depths, and model pairs (\S\ref{app:rank}), and (iii)~the formal \emph{Rank of the World} hierarchy and geometric remarks (\S\ref{app:world_rank}). All raw tables are consolidated in \S\ref{app:tables}.

\subsection{Directional selectivity, shared substrate, and native-model projection}\label{app:subspaces}
\begin{figure}[t]
\centering\includegraphics[width=\linewidth]{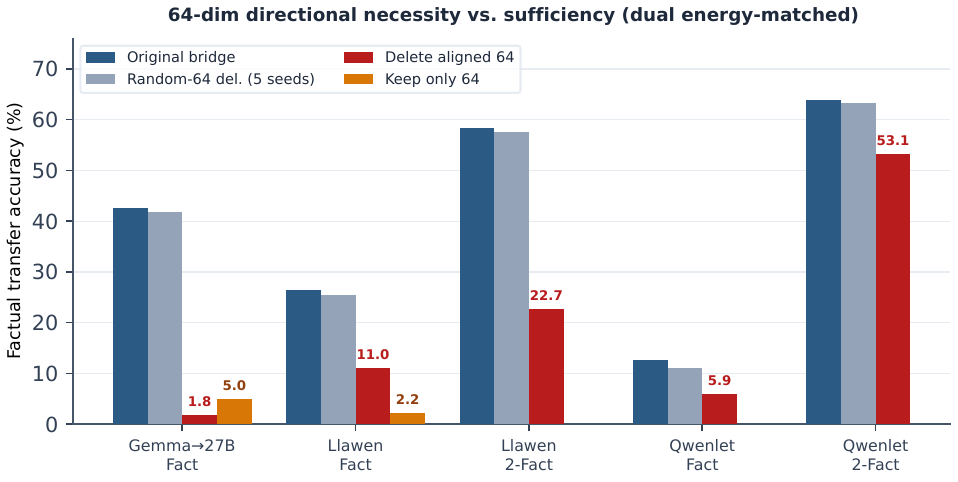}
\caption{\textbf{64-dim directional necessity vs.\ sufficiency (dual energy-matched; Table~\ref{tab:dir64}).} Deleting 64 aligned donor directions collapses factual transfer across 3B--31B scales while energy-matched random deletions remain near original accuracy, yet keeping only those 64 directions also fails.}
\label{fig:subspace_controls}
\end{figure}

\paragraph{Necessity without sufficiency (Figure~\ref{fig:subspace_controls}, Table~\ref{tab:dir64}).}
Removing just 64 aligned donor directions collapses single-position factual transfer across 3B--31B scales, yet keeping only those 64 directions fails on both swaps and autonomous generation. We extract 64 unit directions $H \in \mathbb R^{d_D \times 64}$ as principal-angle bisectors between the top-256 right singular subspace of $W$ and the top-256 donor subspace of CounterFact cross-covariance, deleting them via $Wx + b - WHH^\top(x-\mu_D)$ against five random 64-dim orthonormal deletions matched in \emph{both} centered input and output energy ($<0.08\%$ max error). Evaluations span paired CounterFact swaps ($n=382$ on Gemma$\to$27B; $n=363$ on Llawen) and synthetic \emph{2-Fact} color-binding swap groups (two-subject attribute-color prompts evaluating simultaneous entity--attribute binding). At 30B scale, deleting 1.2\% of donor dimensions drops factual transfer from 42.63\% to \textbf{1.84\%} (vs.\ 41.79\% energy-matched random), whereas keeping \emph{only} those 64 directions drops CounterFact to 2.2--5.0\% and Llawen autonomous GSM8K/LAMBADA to 0.0\%. On Llawen, deleting the 64 directions shared between $W$ and a dedicated Plato's Key rotation (\texttt{PK}) degrades both maps ($26.5\%\to 11.3\%$ on $W$; $30.0\%\to 24.2\%$ on \texttt{PK}), whereas deleting 64 $W$-private residual directions leaves \texttt{PK} intact (31.7\%).

\paragraph{Shared computational scaffold vs.\ task-specific directions.}
Decomposing four 64-dim task projectors ($m\in\{\text{fact, math, language, code}\}$) into a shared top-eigenvector subspace and orthogonal task-specific complements reveals clean block-diagonal energy separation (16+16 split: Llawen 21.5\% shared, 18.5\% in-task vs.\ 1.5\% out-of-task; Gemma$\to$27B 50.7\% shared vs.\ 7.3\% specific). Causally, across two independent Llawen GSM8K splits ($n=32$ items/split), jointly deleting 16 shared + 16 math-specific directions collapses accuracy from \textbf{40.6\% / 50.0\%} to \textbf{6.3\% / 6.3\%}; restoring the shared scaffold alone recovers \textbf{25.0\% / 34.4\%} (vs.\ 12.5\% / 18.8\% for math-specific alone), and deleting shared directions extracted \emph{without math data} still halves GSM8K to \textbf{21.9\%} (vs.\ 39.4\% 5-seed random).

\paragraph{Native 27B column-space projection.}
Projecting intact Qwen3.8-27B mid-layer activations (block 32, $d=5{,}120$) onto the 2,560-dim column space of the 4B$\to$27B bridge discards half its dimensions with zero MATH-500 loss. On length-stratified FP32 chat slices ($n=100$ items per task), column-space projection scores \textbf{83.0\%} on MATH-500 (vs.\ 82.0\% native and 73.0--76.0\% across three energy-matched random 2,560-dim subspaces, \textbf{$+8.3$~pp} over random) and 94.0\% on GSM8K (native 97.0\%, random 94.0--95.0\%).

\subsection{Low-rank re-embedding: protocol, controls, and depth$\times$rank tomography}\label{app:rank}
\paragraph{Protocol, initialization, and spectral diagnostics (Figure~\ref{fig:objective_init}b, Table~\ref{tab:reembed_small}).}
All end-to-end low-rank bridges parameterize $z_t = UVx_t + b$, warm-start $(U,V)$ from the trained full-rank KL parent's truncated SVD, and train under pure forward KL (weight decay 0.01 on $U,V$, 0 on $b$). Warm-start choice is decisive: at fixed budget on Llawen ($r=256$, 3k KL steps; Figure~\ref{fig:objective_init}b), parent-KL SVD beats closed-form Procrustes SVD, random orthogonal, and bias-only initialization monotonically---delivering a $3.0\times$ gain on GSM8K and MATH-500 over bias-only. Conversely, post-hoc truncation without retraining is far looser: on 30B Gemma$\to$27B ($d=5{,}120$), post-hoc Fisher ordering requires $r\ge 3{,}072$ for near-full math ($>10\times$ wider than re-embedded $r=256$), and on Qwenlet multiple-choice, KL re-embedding lifts exact same-rank SVD initialization on HellaSwag by $+35.5$~pp at $r=64$ ($26.4\%\to 61.9\%$). Spectral diagnostics of the full-rank 30B parent matrices further rule out trivial residual-stream spectral decay: full-rank Pure-KL $W$ ($5{,}120\times 5{,}376$) has effective rank \textbf{3,003.5} (stable rank 91.4; top-512 singular values capture only 74.8\% of spectral energy), confirming that end-to-end $r=512$ re-embedding actively repacks output-potent signal.

\begin{figure*}[t]
\centering\includegraphics[width=\textwidth]{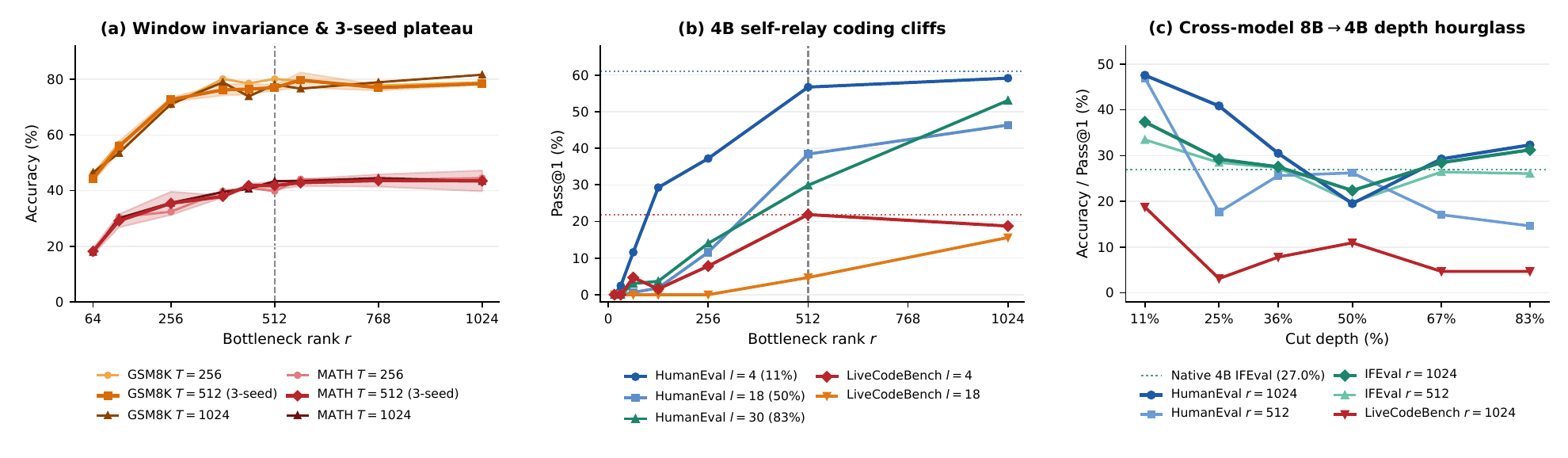}
\caption{\textbf{Window-length invariance, 3-seed plateau, and 42-cell executable coding / instruction tomography.} (a)~\emph{Qwen3-4B-Base $l=18$ (50\%):} matching 131,072 tokens/step across $T\in\{256, 512, 1{,}024\}$ yields GSM8K and MATH-500 curves closely tracking the shaded 3-seed $\pm 1$~std band (Table~\ref{tab:dense_seeds}). (b)~\emph{4B self-relay coding cliffs:} HumanEval (164) and LiveCodeBench v6 (64) show a steep $r=256\to 512$ cliff reaching full native LiveCodeBench pass@1 (21.9\%, dotted) at shallow cuts while mid-layer $l=18$ shifts outward to $r=1{,}024$. (c)~\emph{Cross-model Qwen3-8B$\to$4B 2D depth slices (companion to Figure~\ref{fig:subspaces}c--e):} HumanEval, IFEval (541), and LiveCodeBench reproduce the 50\%--67\% mid-network trough, with shallow and deep $r=1{,}024$ cuts exceeding native 4B IFEval (27.0\%, dotted; Table~\ref{tab:code_tomo}).}
\label{fig:code_controls}
\end{figure*}

\paragraph{Statistical controls: three-seed replication and window-length invariance (Figure~\ref{fig:code_controls}a, Table~\ref{tab:dense_seeds}).}
Controlled 27-run dense sweeps at the Qwen3-4B-Base midpoint ($l=18$, 1k KL steps, $n=256$) rule out both single-seed noise and $T=512$ window-length coincidence. Across three seeds (\texttt{seed} $\in\{0,101,202\}$), validation KL spreads by $<0.002$~nat and accuracy std stays $\pm 0.7$--$1.4$~pp around $r=448$--$512$, with GSM8K reaching 97\% of its $r=1{,}024$ asymptote by $r=384$ and MATH-500 entering its plateau at $r=448$--$512$ (96\% of asymptote). Varying sequence length across $T\in\{256, 512, 1{,}024\}$ at constant tokens/step ($B\in\{512,256,128\}$) produces curves closely tracking the three-seed variance band across every rank (Figure~\ref{fig:code_controls}a).

\begin{figure*}[t]
\centering\includegraphics[width=\textwidth]{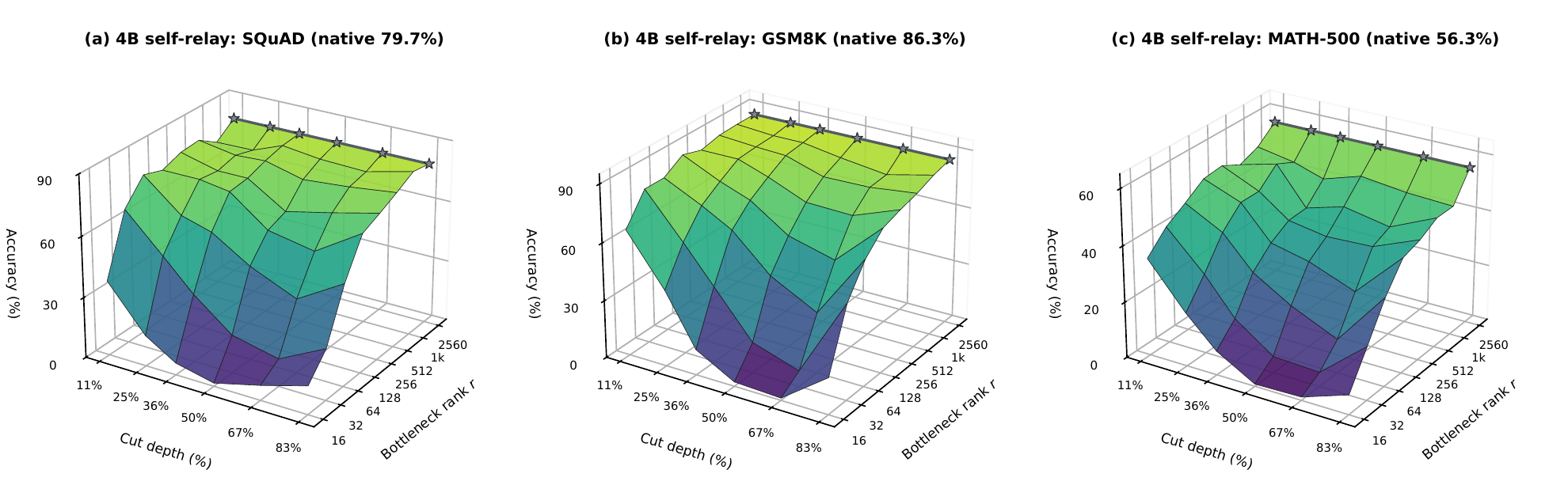}
\caption{\textbf{Complete 42-cell 4B self-relay 3D hourglass phase diagrams (Qwen3-4B-Base, pure KL, $n=256$).} Anchored along the back ridge ($r=2{,}560$, gray stars) by the native identity ceiling: (a)~SQuAD (native 79.7\%), (b)~GSM8K (native 86.3\%), and (c)~MATH-500 (native 56.3\%) each form a smooth hourglass trough near 50--67\% depth rising symmetrically toward shallow (11\%) and deep (83\%) cuts, mirroring the cross-model \texttt{Qwen3-8B}$\to$\texttt{Qwen3-4B} surfaces in Figure~\ref{fig:subspaces}c--e.}
\label{fig:self_relay_3d}
\end{figure*}

\paragraph{Depth$\times$rank hourglass tomography across tasks and models (Figures~\ref{fig:subspaces}c--e, \ref{fig:self_relay_3d}, \ref{fig:code_controls}b--c; Table~\ref{tab:code_tomo}).}
Complete 42-cell ($6\text{ depths}\times 7\text{ ranks}$) pure-KL tomography forms a smooth, symmetric \emph{hourglass} across reading and math (Figure~\ref{fig:self_relay_3d}): shallow $l=4$ (11\%) and deep $l=30$ (83\%) recover rapidly at low rank, whereas mid-to-late cuts ($l=18, 24$; 50--67\%) form the widest trough. Extending both 42-cell grids to full HumanEval (164), LiveCodeBench v6 stdin (64), and IFEval (541; Figure~\ref{fig:subspaces}c--e, Figure~\ref{fig:code_controls}b--c, Table~\ref{tab:code_tomo}) reveals the sharpest phase cliff yet: on 4B self-relay, LiveCodeBench stays near zero for $r\le 256$ before jumping to 100--107\% of native at $r=512$ on shallow cuts (and shifting to $r=1{,}024$ at mid/deep cuts). Cross-model Qwen3-8B$\to$4B reproduces the exact 50--67\% hourglass trough across all three hard benchmarks while surpassing native 4B IFEval (27.0\%) at both shallow (37.3\%) and deep (31.2\%) $r=1{,}024$ cuts. Extending low-rank coding tests to a 30B MoE reasoning model (Qwen3-30B-A3B-Thinking, 48 layers, $d=2{,}048$), a single $r=512$ self-relay bottleneck retains \textbf{96.4\% / 97.1\% / 92.8\%} of native HumanEval (84.8\%) and \textbf{93.3\% / 93.3\% / 86.7\%} of native LiveCodeBench (23.4\%) across 25\%, 50\%, and 75\% cut depths.

\begin{figure*}[t]
\centering\includegraphics[width=\textwidth]{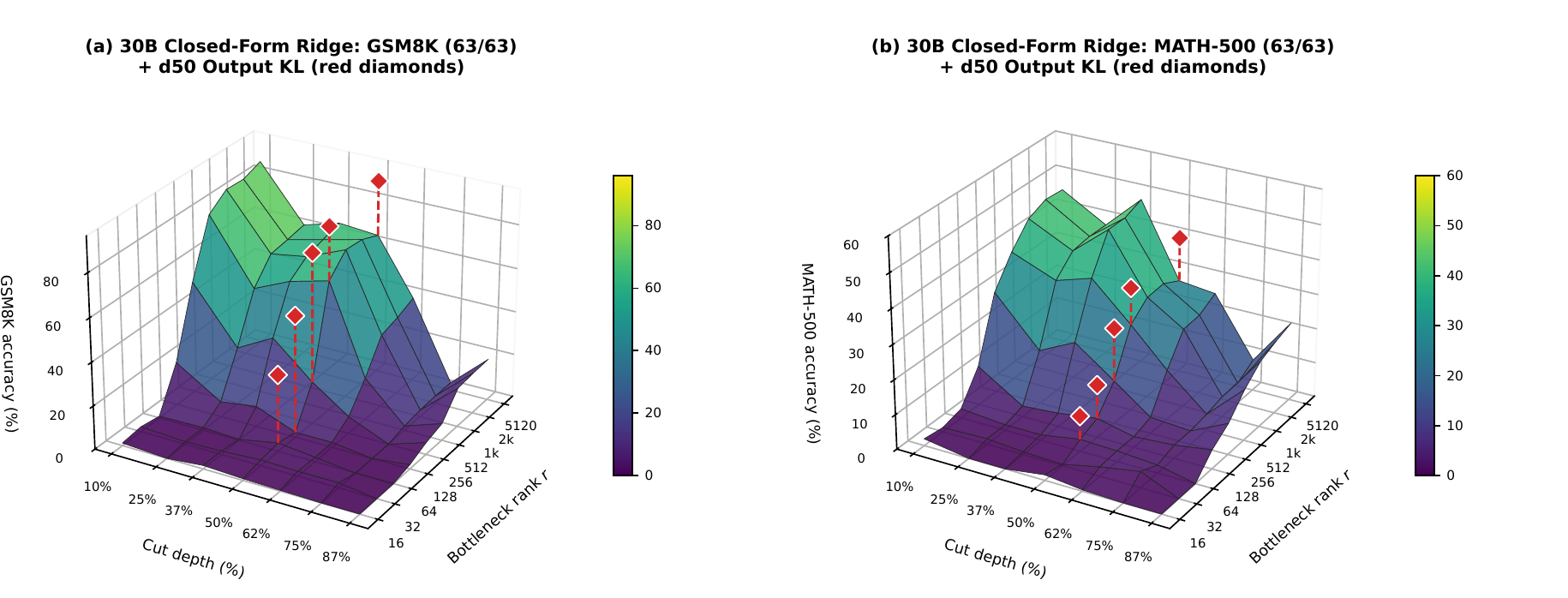}
\caption{\textbf{30B cross-family zero-gradient closed-form reduced-rank ridge vs.\ output KL (Gemma-4-31B$\to$Qwen3.8-27B, all 63/63 grid points, $n=256$).} (a)~GSM8K and (b)~MATH-500 (\texttt{math\_verify} v0.8.0) across seven cut depths (10\%--87\%) and nine ranks ($r\in\{16,\dots,5{,}120\}$; full table in Table~\ref{tab:ridge30b}). While full-rank ridge remains strong at shallow cuts (\texttt{d10}--\texttt{d37}), it lags matched-cut \texttt{d50} output KL sharply, drops into a \texttt{d75} valley (3.5\% / 9.0\%) before a partial \texttt{d87} rebound (19.1\% / 22.7\%), and collapses below $r=512$. Red diamonds overlay \texttt{d50} pure output KL ($r\in\{64, 128, 256, 512, 5{,}120\}$) towering above the matched-cut ridge slice.}
\label{fig:ridge3d}
\end{figure*}

\paragraph{30B closed-form reduced-rank ridge baseline (63/63 grid; Figure~\ref{fig:ridge3d}, Table~\ref{tab:ridge30b}).}
Complete 7-depth $\times$ 9-rank zero-gradient ridge tomography on 30B Gemma-4-31B$\to$Qwen3.8-27B ($d=5{,}120$, 4.44M position-0-excluded tokens) reveals that objective sensitivity depends sharply on cut depth and bottleneck rank. At very shallow cuts (\texttt{d10}--\texttt{d37}), where donor states remain close to lexical embeddings and the frozen reader retains most of its nonlinear depth, full-rank closed-form ridge performs strongly (reaching 86.3\% GSM8K at \texttt{d10} and 48.1\% MATH-500 at \texttt{d37}---above midpoint KL's 39.5\% MATH-500). At the matched \texttt{d50} ($30\to32$) midpoint and across low-rank bottlenecks, however, closed-form ridge falls far behind output KL: full-rank \texttt{d50} ridge lags pure KL by 25.0~pp on GSM8K and 12.5~pp on MATH-500, plunges into a deep \texttt{d75} valley (3.5\% / 9.0\%) before a partial \texttt{d87} rebound (19.1\% / 22.7\%), and collapses below $r=512$---trailing \texttt{d50} output KL by $4.0\times$ on GSM8K at $r=256$ and $9.0\times$ at $r=64$.

\subsection{Formal statement and geometric remarks on the Rank of the World conjecture}\label{app:world_rank}
\paragraph{Formal definition and three-tier hierarchy.}
To make Eq.~\ref{eq:world_rank} precise and exclude finite-set memorization, fix two model families $(\mathcal D, \mathcal R)$ with maximum ambient rank $d = \min(d_D, d_R)$, a cut-layer rule, an out-of-sample bridge training protocol and budget (disjoint from evaluation items), a decoding protocol, a finite suite $\mathcal C$ of open held-out task distributions $\mathcal P_c$, and a tolerance $\epsilon > 0$. For a \emph{single} shared bridge $(\tilde W, \tilde b)$ relative to its full-rank parent $(W, b)$, define \emph{joint retention} $R_{\mathcal D,\mathcal R}(\tilde W, \tilde b; \mathcal C) = \min_{\mathcal P_c\in\mathcal C} \E_{x\sim\mathcal P_c}[\mathrm{Perf}(\tilde W,\tilde b;x)] / \E_{x\sim\mathcal P_c}[\mathrm{Perf}(W,b;x)]$ and the minimum generalizable joint ambient rank:
\begin{equation}
\begin{aligned}
r_\epsilon^*(\mathcal D, \mathcal R; \mathcal C) = \min\Big\{k : \exists\,(\tilde W, \tilde b),\ \mathrm{rank}(\tilde W)\le k,\\
R_{\mathcal D,\mathcal R}(\tilde W, \tilde b; \mathcal C) \ge 1 - \epsilon\Big\}.
\end{aligned}
\label{eq:world_rank_formal}
\end{equation}
The \textbf{Rank of the World conjecture} separates into three strictly nested asymptotic levels (with empirical power-law diagnostics $r_\epsilon^*(\mathcal C, d) \asymp a\,d^\gamma$ and task stratification $r_\epsilon^*(\mathcal P_{\text{fact/read}}, d) \ll r_\epsilon^*(\mathcal P_{\text{math}}, d)$):
\begin{itemize}
\item \textbf{Level~1 (sublinear scaling):} $r_\epsilon^*(\mathcal C, d) = o(d)$, i.e., $\lim_{d\to\infty} r_\epsilon^*(\mathcal C, d)/d = 0$.
\item \textbf{Level~2 (width-bounded functional rank):} $r_\epsilon^*(\mathcal C, d) = O(1)$, i.e., $\sup_{d} r_\epsilon^*(\mathcal C, d) \le r_\infty(\mathcal C) < \infty$, saturating toward a finite model-width-independent scale decoupled from parameter scaling laws.
\item \textbf{Level~3 (world-structure scaling):} $r_\epsilon^*(\mathcal C, d) \to r_{\mathrm{world}}(\mathcal C)$, governed primarily by the recoverable relational complexity of the underlying world rather than surface rendering, training objective, or reader idiosyncrasies.
\end{itemize}

\paragraph{Why width invariance alone does not identify intrinsic manifold dimension: a 1-D world requiring rank 512.}
Consider a one-dimensional world parameterized by a single circle angle $\theta \in \mathbb R/(2\pi\mathbb Z)$ whose donor representation stacks 256 Fourier harmonics, $x(\theta) = (\cos k\theta, \sin k\theta)_{k=1}^{256} \in \mathbb R^{512}$, targeting $\operatorname{softmax}([x(\theta); 0])$. Although the world has only \emph{one} intrinsic degree of freedom and embeds continuously in $\mathbb R^2$, Fourier orthogonality yields $\operatorname{Cov}(x) = \frac{1}{2}I_{512}$, so the affine hull spans all 512 dimensions. A frozen linear-readout reader ($z \mapsto \operatorname{softmax}([z; 0])$) strictly requires exact affine rank $r = 512$ (and still requires $r \ge 461$ under a 10\% relative squared-error budget on reference-class log odds), whereas a frozen nonlinear reader that reconstructs harmonics via $(\cos\theta + i\sin\theta)^k$ achieves the exact same output distribution with rank $r = 2$ (rank 1 is impossible since no continuous map $S^1 \to \mathbb R$ is injective by Borsuk--Ulam). Zero-padding both models to $d=2{,}560$, $5{,}120$, or $10{,}240$ leaves both ranks strictly invariant to width. Thus, minimal affine communication rank jointly reflects both world representation geometry and the frozen reader's nonlinear recovery capacity.

\paragraph{Remark: linear-readout world-kernel intuition and falsification roadmap.}
In the idealized limit of single-message transmission under a fixed affine readout $A$ and exact parent realization $L = AW_0X$ over $K$ centered predictive tests \citep{psr} and $N$ histories, standard Eckart--Young optimality directly equates minimal bridge rank to the rank of the predictive test-response Gram matrix $K_{\text{test}} = \frac{1}{N}L^\top L$, with rank-$r$ squared error governed by its spectral tail. Deep nonlinear readers and multi-token sequential rollout relax this linear identity into the pullback Fisher spectrum measured by SCC. Empirically, proportional width scaling ($\gamma \approx 1$) across controlled multi-width sweeps ($d \in [1{,}024, 6{,}144+]$) would falsify Levels~1--2, while separating Level~3 from a shared language/NTP \emph{induced world kernel} \citep{balestriero} or per-token nonlinear compression requires controlled synthetic-world tests with known factored latent structure \citep{shai}, varying latent factor coupling at fixed model width and varying rendering/objectives at fixed world dynamics.

%% file: vision.tex
\section{Breadth of transfer: additional pairs, swaps, vision, and frontier benchmarks}
This appendix provides the supporting evidence for Sections~\ref{sec:gen_results} and~\ref{sec:platonic}: smaller 3B--8B cross-family and within-family relays (full breakdown in Table~\ref{tab:inherit_small}, \S\ref{app:tables})\label{app:archive}, single-position factual swaps across layer cuts (\S\ref{app:key}), zero-shot visual transfer (\S\ref{app:vision}), and frontier coding/instruction/science benchmarks (\S\ref{app:frontier}).

\subsection{Single-position transfer across layers and language distribution}\label{app:key}
\begin{figure*}[t]
\centering\includegraphics[width=\textwidth]{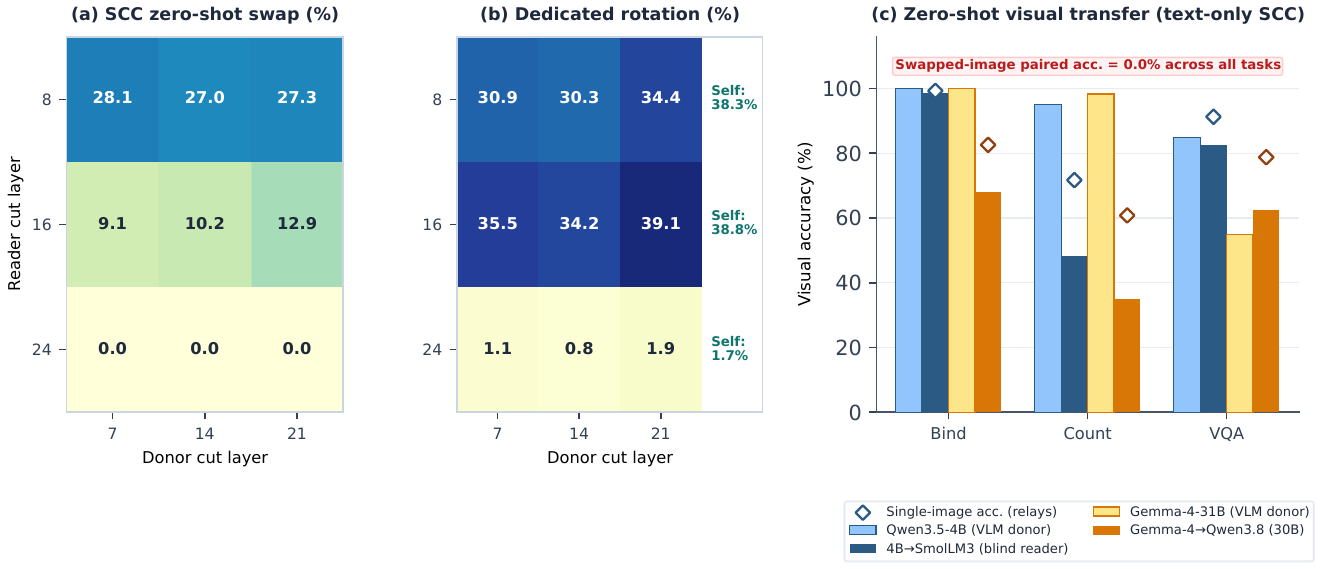}
\caption{\textbf{Single-position CounterFact layer-cut grid and zero-shot visual transfer.} (a--b)~$3\times 3$ Llawen cut-layer heatmaps comparing unmodified SCC zero-shot factual swaps against dedicated Plato's Key rotations (with native Qwen3.5-4B self-exchange annotated along the right edge; Table~\ref{tab:keygrid}): transfer persists across early-to-mid reader cuts before collapsing near the output head ($j=24$). (c)~Zero-shot visual transfer using bridges trained solely on text (bars: paired accuracy; diamonds: single-image accuracy; swapped-image paired accuracy is strictly 0.0\% across every task; Table~\ref{tab:m1detail}).}
\label{fig:transfer_visuals}
\end{figure*}

\paragraph{CounterFact selection and $3\times 3$ cut grid (Figure~\ref{fig:transfer_visuals}a--b, Table~\ref{tab:keygrid}).}
Unmodified generation bridges match dedicated Plato's Key rotations zero-shot across scales, and single-position transfer persists across early-to-mid reader cuts before vanishing near the output head ($j=24$). We pair CounterFact subjects within a relation requiring distinct single-token answers known to both models and exact subject boundaries. On Gemma-4-31B$\to$Qwen3.8-27B ($30\to32$, $n=382$ paired swaps), pure KL reaches 42.6\% vs.\ 44.2\% dedicated rotation ($-1.6$~pp%
) and 0.0\% mismatch/self-writeback. At Llawen $14\to8$, the generation bridge reaches 26.2\% on the full paired test split ($n=363$, vs.\ 0.6\% mismatched, 3.9\% without bias, 29.5\% dedicated rotation, and 38.0\% native self-exchange).

\subsection{Zero-shot transfer on visual inputs}\label{app:vision}
Text-only affine bridges generalize zero-shot to visual inputs across within-family VLMs, 30B cross-family VLMs, and a pure-text blind reader, with swapped-image paired accuracy strictly at 0.0\% (Figure~\ref{fig:transfer_visuals}c, Table~\ref{tab:m1detail}). Images pass through the donor's visual encoder and lower blocks, every position crosses the frozen text bridge $Wx+b$, and the frozen reader suffix generates autonomously under a bare QA prompt (\texttt{[IMAGE] <question> Answer:}) that avoids unseen chat-tag mismatch. Complementary-pair accuracy $\frac{1}{N}\sum_i \mathbf 1[\hat y_i^A=y_i^A]\mathbf 1[\hat y_i^B=y_i^B]$ ($n=72$ color binding, $n=60$ counting, $n=40$ VQA v2 \citep{vqav2}) prevents constant-answer language priors from exceeding 0\%.

\subsection{Frontier benchmarks and long-horizon stability}\label{app:frontier}
On coding and strict instruction following (non-thinking chat, direct ID, isolated sandbox), 4B$\to$27B response-KL transfers substantial capability beyond native 4B: LiveCodeBench Pass@1 ($n=64$) moves from 21.9\% (4B) to \textbf{31.3\%} (4B$\to$27B) vs.\ 51.6\% (27B), with matching format-failure rates between the bridge and 27B (31.3\% vs.\ 29.7\%); IFEval ($n=541$) reaches \textbf{59.3\% vs.\ 83.2\%} prompt-strict and \textbf{69.9\% vs.\ 88.1\%} instruction-strict. On 4-order GPQA Diamond (Table~\ref{tab:inherit}), Gemma-4-31B$\to$Qwen3.8-27B matches native Gemma on single-order (42.9\%) and 4-order mean (38.4\% vs.\ 38.8\%).

\paragraph{Open-ended and multi-kilotoken stability at 30B scale.}
On Gemma-4-31B$\to$Qwen3.8-27B ($30\to 32$), pure output KL (both full-rank and $r=512$) sustains open-ended sampling where closed-form ridge collapses: under free sampling ($T=0.7$, $\text{top\_}p=0.95$, non-repetitive survival $\text{Rep4}<0.35$), Pure-KL Full (67.9\% in $[0,512)$ tokens, 23.1\% in $[512,1024)$) and Pure-KL $r=512$ (67.9\% / 25.0\%) match or exceed native Qwen3.8-27B (61.3\% / 15.4\%), whereas \texttt{d50} Ridge Full collapses immediately (18.8\% / 3.1\%, $\text{Rep4}=0.514$). Furthermore, despite training on 512-token windows, Pure-KL Full extrapolates $16\times$ to 4K--8K multi-needle retrieval and 4-hop variable tracking at 100\% / 96\% (4K) and 100\% / 84\% (8K), and achieves 66.6\% fact coverage on 10-fact long-form synthesis ($\ge 1{,}500$ words, doubling \texttt{d50} Ridge's 32.8\%).

%% file: supplement.tex
\section{Extended outlook and concurrent work}\label{app:boundaries}
This appendix outlines longer-term research directions beyond Section~\ref{sec:conclusion} (\S\ref{app:outlook}) and positions our work relative to concurrent studies (\S\ref{app:concurrent}).

\subsection{Extended outlook}\label{app:outlook}
Beyond the scope boundaries already noted in Sections~\ref{sec:prh_discussion}, \ref{sec:subspaces}, and~\ref{sec:conclusion}, modular affine relays point to three longer-term avenues:
\begin{enumerate}
\item \textbf{Testing the PRH across physical and biological substrates.} Extending functional affine relays beyond text-centric LLMs to embodied robotics, world models, audio, and neural recordings (e.g., fMRI or ECoG) \citep{caucheteux,tang} can test whether affinely accessible subspaces span genuinely distinct sensory modalities without shared multimodal pretraining \citep{koepke,gideoni}.
\item \textbf{Composable canonical hubs.} Replacing $O(M^2)$ pairwise maps with gauge-consistent transitive composition or shared encoder--decoder hubs ($D_B E_A$) requiring $O(M)$ interfaces across $M$ heterogeneous models remains an open architectural challenge.
\item \textbf{Evolutionary cross-family recombination.} Extending evolutionary model merging \citep{evomerge} to modular layer crossover across distinct architectures and tokenizers offers a structured alternative to weight-space averaging.
\end{enumerate}

\subsection{Comparison with concurrent and related work}\label{app:concurrent}
Several closely related studies investigate cross-model linear alignment, grafting, and cross-tokenizer mapping; we highlight the structural differences below.

\paragraph{Fung \& Heidari~\citep{fung}.}
Fung \& Heidari study forward-pass skill composition across five small LLM families by fitting and freezing a hidden-state ridge map and then fine-tuning donor and recipient weights on synthetic tasks. Because both backbones are updated rather than kept strictly frozen, their protocol targets skill grafting rather than non-invasive probing of native pretrained models or 30B autonomous reasoning; their finding that rigid rotations degrade sharply relative to ridge complements our objective analysis (\S\ref{sec:objective}).

\paragraph{Identifiable Key / iKey~\citep{ikey} and TransLatent~\citep{translatent}.}
Zheng~\citep{ikey} recovers cross-model orthogonal rotations without paired data via ICA and concept-graph matching (evaluating factual swaps, steering, and short cross-lingual completions across 1.5B--14B models), while Greenhalgh et al.~\citep{translatent} construct a unified orthogonal frame across 20 models (135M--72B) evaluated on supplied-text loss, transferable SAEs, steering, local swaps, and prefill-injected image captioning into intact text receivers. Our work complements these universal-frame studies by removing the reader's lower layers so $(W,b)$ serves as the sole closed-loop mid-network channel at every generated token across tokenizers and 30B architectures, evaluating autonomous multi-step reasoning and end-to-end low-rank re-embedding.

\paragraph{DVLM~\citep{dvlm} and Plato's Key~\citep{keypaper}.}
Chen et al.~\citep{dvlm} achieve cross-tokenizer on-policy distillation by decoding student tokens into teacher groups processed alongside the native teacher prefix via custom hybrid-prefix attention; our piece-by-piece rule (Eq.~\ref{eq:piece}) adapts the same single-token byte-isolation principle to single-stream, zero-rollback KV-cached inference across frozen halves without prefix duplication. Cheng et al.~\citep{keypaper} expand Plato's Key across 12 base LLMs on single-hop factual swaps, finding comparable single-position transfer across scaled rotations, ridge, MLPs, and KL adapters; moving from single-position recall to full-sequence autonomous generation is precisely what separates rigid rotations, isotropic hidden-state matching, and output KL distillation (\S\ref{sec:objective}, \S\ref{sec:subspaces}).

\paragraph{Other cross-model composition frameworks.}
Concurrent training-free ridge chains \citep{frankenstein} report 54.2\% vs.\ 61.9--67.8\% donor accuracy on MMLU without autonomous generation benchmarks. Other cross-model frameworks also differ structurally from mid-network single-matrix relays: Ventriloquist LLMs \citep{vent} map late activations to a foreign head with donor-tokenizer feedback, PLatour \citep{pact} injects multi-layer signals during prefill while the intact reader decodes, and BTS \citep{bts} coordinates specialized experts; by removing the reader's lower blocks, our relay makes $(W,b)$ the sole channel between the two frozen halves at every generated token.

%% file: tables.tex
\clearpage
\section{Complete reference tables}\label{app:tables}
To keep Appendices~B--F visually focused while preserving full numerical reproducibility, this appendix consolidates all configuration, objective, screening, subspace, low-rank re-embedding, tomography, and transfer tables referenced in the text.

\begin{table}[!htbp]
\centering\scriptsize\setlength{\tabcolsep}{1.9pt}
\caption{\textbf{Controlled objective, ridge-saturation, and hidden-state geometry comparison on Llawen ($14\to8$).} All arms share Eq.~\ref{eq:piece} alignment and clean extraction (\texttt{math\_verify} on MATH-500; generated accuracy, \%; Figure~\ref{fig:objective_init}a). Closed-form fits run in 5--10s; SGD arms train 5k (655M) or 10k (1.31B) tokens. Right columns report mean cosine similarity and relative $\ell_2$ error to native reader states on 756 validation tokens (\S\ref{app:recipes}).}
\label{tab:ninearm}
\begin{tabular*}{\linewidth}{@{\extracolsep{\fill}}lrrrrr@{}}
\toprule
Objective (budget) & SQuAD & GSM & MATH & Cos. & Rel.\,$\ell_2$\\\midrule
Zero bridge & 0.0 & 0.0 & 0.0 & -- & --\\
Orthogonal (91k) & 0.0 & 0.0 & 0.0 & 0.61 & 0.78\\
\midrule
Ridge (10.6k) & 66.0 & 7.0 & 4.3 & -- & --\\
Ridge (92k, w/ pos-0) & 80.1 & 37.9 & 6.6 & -- & --\\
Ridge (91k, no pos-0) & 80.9 & 39.5 & 6.3 & -- & --\\
Ridge (736k, no pos-0) & \textbf{81.6} & 44.1 & 7.4 & \textbf{0.81} & \textbf{0.58}\\
\midrule
Hidden MSE (5k) & 79.7 & 41.8 & 7.4 & 0.79 & 0.60\\
Hard-label CE (5k) & 79.3 & 38.3 & 9.4 & 0.58 & 0.82\\
\textbf{Output KL (5k)} & 80.9 & \textbf{48.8} & \textbf{11.3} & 0.61 & 0.80\\
\textbf{Output KL (10k)} & \textbf{81.6} & \textbf{51.6} & \textbf{12.1} & -- & --\\
\bottomrule
\end{tabular*}
\end{table}

\begin{table}[!htbp]
\centering\scriptsize\setlength{\tabcolsep}{2.2pt}
\caption{\textbf{Five-arm donor necessity ablation at the 50\% midpoint (Qwen3-4B-Base, $l=18$, $d=2{,}560$).} Identical full-rank affine bridge trained for 1,000 pure forward-KL steps ($n=256$ few-shot evaluation; \S\ref{app:recipes}). Replacing the contextual pretrained donor with shuffled history, static Layer-0 embeddings, or randomized blocks collapses closed-loop reasoning.}
\label{tab:donor_ablation}
\begin{tabular*}{\linewidth}{@{\extracolsep{\fill}}lrrrr@{}}
\toprule
Frozen donor ($l{=}18$) & Val KL & SQuAD & GSM & MATH\\\midrule
\textbf{Pretrained (intact)} & \textbf{0.002} & \textbf{79.7} & \textbf{81.3} & \textbf{35.6}\\
Shuffled history & 0.821 & 6.3 & 1.2 & 1.6\\
Layer-0 embed only & 1.413 & 0.4 & 0.0 & 1.2\\
Embed + rand.\ blocks & 3.911 & 0.0 & 0.0 & 0.0\\
Fully random init & 4.933 & 0.0 & 0.0 & 0.0\\
\bottomrule
\end{tabular*}
\end{table}

\begin{table}[!htbp]
\centering\scriptsize
\caption{\textbf{Six-source general-text distillation mixture.} Balanced across Chinese and English by 512-token reader windows (\S\ref{app:data}).}
\label{tab:corpus}
\begin{tabular*}{\linewidth}{@{\extracolsep{\fill}}lr@{}}
\toprule
Source & Window share \\
\midrule
Chinese Wikipedia (November 2023) & 25.00\% \\
SkyPile-150B & 25.00\% \\
OpenWebText & 18.75\% \\
English Wikipedia (November 2023) & 12.50\% \\
CC-News & 12.50\% \\
TinyStories & 6.25\% \\
\bottomrule
\end{tabular*}
\end{table}

\begin{table}[!htbp]
\centering\scriptsize\setlength{\tabcolsep}{2.6pt}
\caption{\textbf{Dual-energy-matched deletion vs.\ keeping only 64 aligned directions (accuracy, \%).} Full-vocabulary argmax on CounterFact swaps ($n=382$ Gemma$\to$27B; $n=363$ Llawen) and synthetic two-fact color-binding swap groups vs.\ five random 64-dim deletions matched in centered input and output energy; `Only 64' retains only those 64 directions at fixed bias $b$ (visualized in Figure~\ref{fig:subspace_controls})%
.}
\label{tab:dir64}
\begin{tabular*}{\linewidth}{@{\extracolsep{\fill}}lrrrr@{}}
\toprule
Pair / Task & Orig. & Del.\ 64 & Rand.\ (5) & Only 64\\
\midrule
Gemma$\to$27B Fact & 42.63 & \textbf{1.84} & 41.79 & \textbf{5.00}\\
Llawen Fact & 26.45 & \textbf{11.02} & 25.51 & \textbf{2.20}\\
Llawen 2-Fact & 58.40 & \textbf{22.66} & 57.66 & --\\
Qwenlet Fact & 12.55 & \textbf{5.88} & 11.06 & --\\
Qwenlet 2-Fact & 63.87 & \textbf{53.13} & 63.28 & --\\
\bottomrule
\end{tabular*}
\end{table}

\begin{table}[!tbp]
\centering\scriptsize\setlength{\tabcolsep}{4pt}
\caption{\textbf{Single-position factual transfer accuracy (\%) across nine Llawen cuts on CounterFact.} `Self' is native Qwen3.5-4B exchange (visualized in Figure~\ref{fig:transfer_visuals}a--b).}
\label{tab:keygrid}
\begin{tabular*}{\linewidth}{@{\extracolsep{\fill}}lrrrr@{}}
\toprule
Cut & Relay dev & Relay test & Rotation test & Self\\\midrule
$7\to8$ & 29.7 & 28.1 & 30.9 & 38.3\\
$14\to8$ & 24.2 & 27.0 & 30.3 & 38.3\\
$21\to8$ & 28.1 & 27.3 & 34.4 & 38.3\\
\midrule
$7\to16$ & 6.2 & 9.1 & 35.5 & 38.8\\
$14\to16$ & 7.8 & 10.2 & 34.2 & 38.8\\
$21\to16$ & 7.8 & 12.9 & 39.1 & 38.8\\
\midrule
$7\to24$ & 0.8 & 0.0 & 1.1 & 1.7\\
$14\to24$ & 0.8 & 0.0 & 0.8 & 1.7\\
$21\to24$ & 0.8 & 0.0 & 1.9 & 1.7\\
\bottomrule
\end{tabular*}
\end{table}

\begin{table}[!tbp]
\centering\scriptsize\setlength{\tabcolsep}{1.6pt}
\caption{\textbf{Zero-shot visual transfer with text-only bridges.} Paired/single-image accuracy (\%) on identical held-out complementary pairs ($n=72$ Bind, $n=60$ Count, $n=40$ VQA v2). Swapped-image paired accuracy is 0.0\% across all rows; swapped single-image rates appear in parentheses (visualized in Figure~\ref{fig:transfer_visuals}c; \S\ref{app:vision}).}
\label{tab:m1detail}
\begin{tabular*}{\linewidth}{@{\extracolsep{\fill}}lrrr@{}}
\toprule
System & Bind & Count & VQA\\\midrule
Qwen3.5-4B (VLM) & 100.0/100.0 & 95.0/97.5 & 85.0/92.5\\
\textbf{4B$\to$Smol} & \textbf{98.6}/99.3 (0.7) & 48.3/71.7 (8.3) & \textbf{82.5}/91.3 (8.8)\\
\midrule
Gemma-4-31B & 100.0/100.0 & 98.3/99.2 & 55.0/77.5\\
Qwen3.8-27B & 100.0/100.0 & 100.0/100.0 & 87.5/93.8\\
\textbf{Gemma$\to$27B} & \textbf{68.1}/82.6 (0.0) & 35.0/60.8 (5.8) & \textbf{62.5}/78.8 (12.5)\\
\bottomrule
\end{tabular*}
\end{table}

\begin{table*}[p]
\centering\scriptsize\setlength{\tabcolsep}{2.2pt}
\caption{\textbf{Model specifications and bridge training recipes across all 8 directed relays.} For main-text runs, AdamW uses weight decay 0.01 on the linear map and zero on the bias. A batch of $256\times512$ reader tokens gives 1.31B tokens over 10k steps. D and H denote dense and hybrid attention; $(L,d)$ gives block count and hidden width. Chat percentages refer to continuation only.}
\label{tab:configs}
\begin{tabular*}{\textwidth}{@{\extracolsep{\fill}}llccccl@{}}
\toprule
Relay & Donor $\to$ Reader (Arch; $L$; $d$) & Cut & Align & Steps & LR & Corpus\\
\midrule
Gemma$\to$27B & Gemma-4-31B (D; 60; 5376) $\to$ Qwen3.8-27B (H; 64; 5120) & $30\to32$ & Eq.~\ref{eq:piece} & 10k & $2\mathrm{e}{-4}$ & Six-source mix\\
27B$\to$Gemma & Qwen3.8-27B (H; 64; 5120) $\to$ Gemma-4-31B (D; 60; 5376) & $32\to30$ & Eq.~\ref{eq:piece} & 10k & $2\mathrm{e}{-4}$ & Six-source mix\\
4B$\to$27B & Qwen3.5-4B (H; 32; 2560) $\to$ Qwen3.8-27B (H; 64; 5120) & $16\to32$ & Direct & 10k+1k & $2\mathrm{e}{-4}$ & Base + 10\% chat\\
27B$\to$4B & Qwen3.8-27B (H; 64; 5120) $\to$ Qwen3.5-4B (H; 32; 2560) & $32\to16$ & Direct & 10k / +1k & $2\mathrm{e}{-4}$ & Base / +10\% chat\\
Llawen & Llama-3.2-3B (D; 28; 3072) $\to$ Qwen3.5-4B (H; 32; 2560) & $14\to8$ & Eq.~\ref{eq:piece}/\ref{eq:relay} & 5k / 10k & $6\mathrm{e}{-5}$ & Six-source mix\\
Qwenlet & Qwen3-8B (D; 36; 4096) $\to$ Qwen3-4B (D; 36; 2560) & $4\to4$ & Shared & 5,824 & $2\mathrm{e}{-4}$ & Multi-source text\\
4B$\to$Smol & Qwen3.5-4B (H; 32; 2560) $\to$ SmolLM3-3B (D; 36; 2048) & $18\to20$ & Eq.~\ref{eq:relay} & 5k (+512 RL) & $6\mathrm{e}{-5}$ & Text only (no vis.)\\
2B$\to$0.8B (vis.) & Qwen3.5-2B (H) $\to$ Qwen3.5-0.8B (H) & mid$\to$mid & Shared & Pure KL & $2\mathrm{e}{-4}$ & Text only (no vis.)\\
\bottomrule
\end{tabular*}
\end{table*}

\begin{table*}[p]
\caption{\textbf{Smaller 3B--8B cross-family and within-family relays (companion to Table~\ref{tab:inherit}; accuracy, \%).} Evaluated under the base raw-text eight-benchmark suite (distinct tokenizers and full vs.\ hybrid attention).}
\label{tab:inherit_small}
\centering\scriptsize\setlength{\tabcolsep}{3.0pt}
\begin{tabular*}{\textwidth}{@{\extracolsep{\fill}}lrrrrrrrr@{}}
\toprule
&\multicolumn{4}{c}{Scoring \& prediction}&\multicolumn{4}{c}{Generated answers}\\
\cmidrule(lr){2-5}\cmidrule(lr){6-9}
Base-protocol system & ARC & Hella & Wino & LAMB. & SQuAD & GSM8K & SVAMP & MATH\\
\midrule
\multicolumn{9}{@{}l}{\textit{3B $\to$ 4B cross-family, cross-tokenizer, full $\to$ hybrid attention}}\\
Llama-3.2-3B (donor) & 45.6 & 74.9 & 69.7 & 70.1 & 57.3 & 29.7 & 48.4 & 1.2\\
Qwen3.5-4B (reader) & 55.3 & 75.6 & 70.6 & 67.9 & 75.6 & 78.2 & 84.1 & 43.4\\
\textbf{Llawen} ($14\to8$, KL+GRPO) & 52.9 & 71.8 & 68.1 & 64.4 & \textbf{81.0} & 48.4 & 67.3 & 14.8\\
\midrule
\multicolumn{9}{@{}l}{\textit{8B $\to$ 4B within-family scale transfer (pure KL, zero RL)}}\\
Qwen3-8B (donor) & 56.6 & 78.8 & 72.6 & 71.1 & 76.0 & 85.2 & 89.3 & 53.6\\
Qwen3-4B (reader) & 51.4 & 74.1 & 69.9 & 69.0 & 78.8 & 85.1 & 88.8 & 47.2\\
\textbf{Qwenlet} ($4\to4$, pure KL) & 54.7 & 73.1 & 70.6 & 67.3 & \textbf{77.9} & \textbf{83.7} & \textbf{88.5} & \textbf{47.8}\\
\bottomrule
\end{tabular*}
\end{table*}

\begin{table*}[p]
\centering\scriptsize\setlength{\tabcolsep}{3.0pt}
\caption{\textbf{Dense nine-rank three-seed replication and window-length invariance on Qwen3-4B-Base ($l=18$, 1k KL steps, $n=256$).} Left: mean $\pm$ std accuracy (\%, \texttt{math\_verify} v0.8.0) across \texttt{seed} $\in\{0, 101, 202\}$ at $T=512$ (Val KL spread $<0.002$~nat). Right: GSM8K / MATH-500 accuracy across $T\in\{256, 512, 1{,}024\}$ at constant tokens/step ($B\in\{512, 256, 128\}$; single-seed $T=512$ column shows \texttt{seed}=0; visualized in Figure~\ref{fig:code_controls}a).}
\label{tab:dense_seeds}
\begin{tabular*}{\textwidth}{@{\extracolsep{\fill}}rcccccc@{}}
\toprule
& \multicolumn{3}{c}{3-seed replication ($T{=}512$, mean $\pm$ std)} & \multicolumn{3}{c}{Sequence-length control (GSM8K / MATH-500)}\\
\cmidrule(lr){2-4}\cmidrule(lr){5-7}
Rank $r$ & SQuAD & GSM8K & MATH-500 & $T{=}256$ ($B{=}512$) & $T{=}512$ ($B{=}256$) & $T{=}1{,}024$ ($B{=}128$)\\
\midrule
64 & 43.9 $\pm$ 2.2 & 44.3 $\pm$ 1.0 & 18.2 $\pm$ 1.1 & 46.1 / 17.6 & 43.4 / 17.6 & 46.5 / 18.0\\
128 & 57.3 $\pm$ 0.5 & 55.9 $\pm$ 2.0 & 29.2 $\pm$ 2.4 & 56.6 / 30.5 & 57.8 / 31.3 & 53.5 / 30.1\\
256 & 65.5 $\pm$ 1.6 & 72.7 $\pm$ 0.8 & 35.4 $\pm$ 4.2 & 70.7 / 32.4 & 73.4 / 39.1 & 71.1 / 35.6\\
384 & 68.4 $\pm$ 2.6 & \textbf{76.2 $\pm$ 2.0} & 37.9 $\pm$ 0.4 & 80.1 / 39.8 & 77.3 / 38.3 & 78.9 / 39.5\\
448 & 69.8 $\pm$ 0.2 & 76.4 $\pm$ 1.9 & \textbf{41.8 $\pm$ 0.7} & 78.5 / 41.0 & 74.2 / 41.4 & 73.8 / 40.6\\
\textbf{512} & \textbf{69.3 $\pm$ 1.8} & \textbf{77.0 $\pm$ 1.0} & \textbf{41.8 $\pm$ 1.4} & \textbf{80.1 / 39.8} & \textbf{77.7 / 43.0} & \textbf{78.1 / 43.4}\\
576 & 67.6 $\pm$ 1.0 & 79.7 $\pm$ 2.7 & 42.8 $\pm$ 1.3 & 79.3 / 44.1 & 77.7 / 43.8 & 76.6 / 43.4\\
768 & 70.3 $\pm$ 1.4 & 77.0 $\pm$ 1.0 & 43.6 $\pm$ 2.2 & 77.7 / 43.8 & 75.8 / 43.0 & 78.9 / 44.5\\
1,024 & 74.6 $\pm$ 2.0 & 78.4 $\pm$ 0.5 & 43.5 $\pm$ 3.8 & 78.9 / 44.5 & 78.1 / 44.1 & 81.6 / 43.4\\
\bottomrule
\end{tabular*}
\end{table*}

\begin{table*}[p]
\centering\scriptsize\setlength{\tabcolsep}{1.6pt}
\caption{\textbf{Complete low-rank re-embedding reference table ($z=UVx+b$, pure KL).} Paired 256-item plain-text few-shot accuracy (\%) and retention vs.\ each sweep's co-evaluated full-rank parent (or $r=768$ reference for Qwen3-8B$\to$4B companion to Figure~\ref{fig:subspaces}c--e; MATH-500 under \texttt{math\_verify} v0.8.0). Bottom-left sub-table adds Gemma-4-31B$\to$Qwen3.8-27B closed-book TriviaQA (EM) and 4-order GPQA Diamond ($^*$above-25\%-chance signal retention; All-4 identical-choice consistency).}
\label{tab:reembed_small}
\begin{minipage}[t]{0.488\textwidth}
\begin{tabular*}{\linewidth}{@{\extracolsep{\fill}}lrrr@{}}
\toprule
Rank (comp.) & SQuAD (ret.) & GSM8K (ret.) & MATH (ret.)\\
\midrule
\multicolumn{4}{@{}l}{\textit{30B mid-layer: Gemma-4-31B$\to$Qwen3.8-27B ($50\%$, $d{=}5{,}120$)}}\\
64 ($80\times$) & 62.5 (76.6\%) & 35.2 (39.3\%) & 10.2 (25.7\%)\\
128 ($40\times$) & \textbf{74.2} (\textbf{90.9\%}) & 55.9 (62.4\%) & 15.2 (38.6\%)\\
256 ($20\times$) & \textbf{80.1} (\textbf{98.1\%}) & 78.5 (87.8\%) & 27.7 (70.3\%)\\
512 ($10\times$) & 79.7 (97.6\%) & \textbf{84.8} (\textbf{94.8\%}) & \textbf{35.6} (\textbf{90.1\%})\\
Full ($1\times$) & 81.6 (100\%) & 89.5 (100\%) & 39.5 (100\%)\\
\midrule
\multicolumn{4}{@{}l}{\textit{Cross-scale mid-layer: 4B$\to$27B ($50\%\to50\%$, $d{=}2{,}560$)}}\\
64 ($40\times$) & \textbf{75.4} (\textbf{92.3\%}) & 44.1 (50.7\%) & 12.9 (23.9\%)\\
128 ($20\times$) & 80.9 (99.0\%) & 55.5 (63.7\%) & 25.4 (47.1\%)\\
256 ($10\times$) & 83.6 (102.4\%) & \textbf{82.4} (\textbf{94.6\%}) & 46.1 (85.5\%)\\
512 ($5\times$) & \textbf{86.7} (\textbf{106.2\%}) & \textbf{84.8} (\textbf{97.3\%}) & \textbf{52.3} (\textbf{97.1\%})\\
Full ($1\times$) & 81.6 (100\%) & 87.1 (100\%) & 53.9 (100\%)\\
\midrule
Rank (Gemma$\to$27B) & TriviaQA (ret.) & GPQA 4-O (sig.$^*$) & All-4\\
\midrule
64 ($80\times$) & 27.3 (57.9\%) & 26.4 (10.8\%) & 1.0\\
256 ($20\times$) & \textbf{43.0} (\textbf{90.9\%}) & \textbf{33.2} (\textbf{63.7\%}) & \textbf{5.1}\\
Full ($1\times$) & 47.3 (100\%) & 37.9 (100\%) & 10.1\\
\bottomrule
\end{tabular*}
\end{minipage}\hfill
\begin{minipage}[t]{0.488\textwidth}
\begin{tabular*}{\linewidth}{@{\extracolsep{\fill}}lrrr@{}}
\toprule
Rank (comp.) & SQuAD (ret.) & GSM8K (ret.) & MATH (ret.)\\
\midrule
\multicolumn{4}{@{}l}{\textit{Within-family shallow: Qwenlet ($4\to4$, $d{=}2{,}560$)}}\\
16 ($160\times$) & 27.7 (38.0\%) & 11.3 (13.4\%) & 2.3 (4.7\%)\\
32 ($80\times$) & 51.6 (70.6\%) & 43.8 (51.8\%) & 7.8 (15.6\%)\\
64 ($40\times$) & \textbf{73.4} (\textbf{100.5\%}) & 62.9 (74.5\%) & 18.4 (36.7\%)\\
128 ($20\times$) & 72.7 (99.5\%) & 74.6 (88.4\%) & 34.0 (68.0\%)\\
256 ($10\times$) & 73.4 (100.5\%) & \textbf{78.5} (\textbf{93.1\%}) & 35.9 (71.9\%)\\
512 ($5\times$) & 73.1 (100.0\%) & 81.3 (96.3\%) & \textbf{46.5} (\textbf{93.0\%})\\
1,024 ($2.5\times$) & \textbf{75.0} (\textbf{102.7\%}) & \textbf{84.8} (\textbf{100.5\%}) & \textbf{55.5} (\textbf{110.9\%})\\
Full ($1\times$) & 73.1 (100\%) & 84.4 (100\%) & 50.0 (100\%)\\
\midrule
\multicolumn{4}{@{}l}{\textit{Cross-model mid-layer: Qwen3-8B$\to$4B ($18\to18$)}}\\
64 ($40\times$) & 42.2 (57.2\%) & 51.2 (65.6\%) & 13.7 (32.8\%)\\
128 ($20\times$) & 56.3 (76.3\%) & 63.3 (81.0\%) & 27.3 (65.3\%)\\
256 ($10\times$) & 68.0 (92.1\%) & 72.3 (92.6\%) & 32.8 (78.5\%)\\
384 ($6.7\times$) & 71.5 (96.9\%) & \textbf{77.0} (\textbf{98.6\%}) & 37.5 (89.7\%)\\
448 ($5.7\times$) & 72.3 (98.0\%) & 75.8 (97.1\%) & 35.9 (85.9\%)\\
512 ($5\times$) & 69.5 (94.2\%) & 72.3 (92.6\%) & \textbf{37.5} (\textbf{89.7\%})\\
576 ($4.4\times$) & 73.1 (99.1\%) & 74.6 (95.5\%) & 39.1 (93.5\%)\\
768 ($3.3\times$) & 73.8 (100\%) & 78.1 (100\%) & 41.8 (100\%)\\
\bottomrule
\end{tabular*}
\end{minipage}
\end{table*}

\begin{table*}[p]
\centering\scriptsize\setlength{\tabcolsep}{2.0pt}
\caption{\textbf{Complete 63-cell 30B zero-gradient closed-form reduced-rank ridge matrix (Gemma-4-31B$\to$Qwen3.8-27B, 4.44M tokens).} GSM8K / MATH-500 accuracy (\%, $n=256$, unified \texttt{math\_verify} v0.8.0; visualized in Figure~\ref{fig:ridge3d}). Bottom row contrasts pure output KL at the exact \texttt{d50} ($30\to32$) cut.}
\label{tab:ridge30b}
\begin{tabular*}{\textwidth}{@{\extracolsep{\fill}}lrrrrrrrrr@{}}
\toprule
Cut / Method & Full & $r{=}2\text{k}$ & $r{=}1\text{k}$ & $r{=}512$ & $r{=}256$ & $r{=}128$ & $r{=}64$ & $r{=}32$ & $r{=}16$\\
\midrule
\texttt{d10} ($6\to6$) & 86.3 / 45.7 & 83.2 / 46.1 & 83.6 / 43.8 & 77.3 / 37.5 & 51.6 / 29.3 & 19.9 / 11.3 & 0.8 / 2.7 & 2.3 / 1.2 & 1.2 / 2.0\\
\texttt{d25} ($15\to16$) & 61.3 / 38.3 & 59.8 / 38.3 & 58.6 / 37.5 & 48.1 / 32.4 & 26.2 / 15.6 & 7.0 / 3.1 & 1.2 / 1.6 & 1.2 / 1.6 & 0.0 / 0.0\\
\texttt{d37} ($22\to24$) & 66.0 / 48.1 & 63.7 / 46.1 & 61.3 / 46.1 & 55.5 / 35.6 & 35.2 / 20.7 & 9.4 / 3.9 & 0.4 / 1.6 & 1.6 / 0.8 & 1.6 / 0.0\\
\texttt{d50} ($30\to32$) & 64.5 / 27.0 & 68.0 / 29.7 & 68.8 / 29.3 & 60.2 / 25.0 & 19.5 / 12.5 & 2.3 / 5.5 & 3.9 / 3.5 & 2.7 / 0.4 & 0.8 / 1.6\\
\texttt{d62} ($38\to40$) & 39.1 / 25.8 & 35.9 / 23.1 & 33.6 / 22.7 & 19.5 / 14.5 & 7.8 / 4.7 & 2.3 / 3.1 & 2.0 / 3.1 & 2.3 / 2.7 & 0.4 / 0.4\\
\texttt{d75} ($45\to48$) & 3.5 / 9.0 & 3.5 / 5.9 & 3.1 / 5.9 & 2.0 / 4.7 & 0.0 / 3.9 & 0.0 / 3.9 & 0.0 / 2.3 & 2.3 / 4.7 & 0.0 / 0.0\\
\texttt{d87} ($52\to56$) & 19.1 / 22.7 & 18.8 / 21.1 & 18.0 / 19.1 & 7.8 / 14.8 & 5.5 / 9.0 & 2.0 / 5.5 & 0.0 / 0.0 & 0.0 / 0.0 & 0.0 / 0.0\\
\midrule
\textbf{\texttt{d50} Output KL} & \textbf{89.5} / \textbf{39.5} & -- & -- & \textbf{84.8} / \textbf{35.6} & \textbf{78.5} / \textbf{27.7} & \textbf{55.9} / \textbf{15.2} & \textbf{35.2} / \textbf{10.2} & -- & --\\
\bottomrule
\end{tabular*}
\end{table*}

\begin{table*}[p]
\centering\scriptsize\setlength{\tabcolsep}{4.0pt}
\caption{\textbf{Representative depth slices from the two 42-cell hard-benchmark KL sweeps (HumanEval / LiveCodeBench / IFEval, \%).} Native Qwen3-4B-Base scores 61.0\% HumanEval (164), 21.9\% LiveCodeBench v6 (64), and 27.0\% prompt-strict IFEval (541); full 42-cell cross-model surfaces appear in Figure~\ref{fig:subspaces}c--e and 2D slices in Figure~\ref{fig:code_controls}b--c.}
\label{tab:code_tomo}
\begin{tabular*}{\textwidth}{@{\extracolsep{\fill}}lrrrr@{}}
\toprule
System / Cut & $r{=}64$ & $r{=}256$ & $r{=}512$ & $r{=}1{,}024$\\
\midrule
\multicolumn{5}{@{}l}{\textit{4B self-relay (HumanEval / LiveCodeBench v6)}}\\
$l{=}4$ (11\%) & 11.6 / 4.7 & 37.2 / 7.8 & \textbf{56.7} / \textbf{21.9} & \textbf{59.2} / 18.8\\
$l{=}13$ (36\%) & 0.0 / 0.0 & 23.8 / 10.9 & \textbf{44.5} / \textbf{23.4} & 38.4 / 17.2\\
$l{=}18$ (50\%) & 0.6 / 0.0 & 11.6 / 0.0 & 38.4 / 4.7 & \textbf{46.3} / \textbf{15.6}\\
$l{=}30$ (83\%) & 3.1 / 0.0 & 14.0 / 1.6 & 29.9 / 7.8 & \textbf{53.1} / \textbf{17.2}\\
\midrule
\multicolumn{5}{@{}l}{\textit{Cross-model Qwen3-8B$\to$4B (HumanEval / LCB / IFEval)}}\\
$l{=}4$ (11\%) & 9.8 / 0.0 / 21.8 & 37.8 / 6.3 / 31.6 & 47.0 / 7.8 / 33.5 & \textbf{47.6} / \textbf{18.8} / \textbf{37.3}\\
$l{=}18$ (50\%) & 0.0 / 0.0 / 22.0 & 9.2 / 1.6 / 16.3 & 26.2 / 4.7 / 19.8 & 19.5 / \textbf{10.9} / 22.4\\
$l{=}30$ (83\%) & 1.2 / 0.0 / 12.9 & 7.9 / 0.0 / 21.4 & 14.6 / 4.7 / 26.1 & \textbf{32.3} / 4.7 / \textbf{31.2}\\
\bottomrule
\end{tabular*}
\end{table*}

%% file: sources.bib
@misc{key,author={Vivien Cheng and Jerry Liu and Morris Yau and Chris R{\'e}},title={{Plato's Key}},year={2026},howpublished={Hazy Research, November 25},note={\url{https://hazyresearch.stanford.edu/blog/2026-11-25-platos-key}}}

@inproceedings{bts,author={Qizhen Zhang and Prajjwal Bhargava and Chloe Bi and others},title={{BTS}: Harmonizing Specialized Experts into a Generalist {LLM}},booktitle={EMNLP},year={2025},note={doi:10.18653/v1/2025.emnlp-main.347}}

@article{huh,author={Minyoung Huh and Brian Cheung and Tongzhou Wang and Phillip Isola},title={{The Platonic Representation Hypothesis}},journal={arXiv preprint arXiv:2405.07987},year={2024}}

@article{korn,author={Simon Kornblith and Mohammad Norouzi and Honglak Lee and Geoffrey Hinton},title={{Similarity of Neural Network Representations Revisited}},journal={arXiv preprint arXiv:1905.00414},year={2019}}

@article{sae,author={Hoagy Cunningham and Aidan Ewart and Logan Riggs and Robert Huben and Lee Sharkey},title={{Sparse Autoencoders Find Highly Interpretable Features in Language Models}},journal={arXiv preprint arXiv:2309.08600},year={2023}}

@article{lenc,author={Karel Lenc and Andrea Vedaldi},title={{Understanding Image Representations by Measuring Their Equivariance and Equivalence}},journal={arXiv preprint arXiv:1411.5908},year={2014}}

@article{bansal,author={Yamini Bansal and Preetum Nakkiran and Boaz Barak},title={{Revisiting Model Stitching to Compare Neural Representations}},journal={arXiv preprint arXiv:2106.07682},year={2021}}

@article{pact,author={Zhenyi Shen and Junru Lu and Wei Liu and others},title={{On the Opportunities and Challenges of Prefill-to-Autoregressive Cross-Model Transfer}},journal={arXiv preprint arXiv:2611.06976},year={2026}}

@article{patch,author={Asma Ghandeharioun and Avi Caciularu and Adam Pearce and Lucas Dixon and Mor Geva},title={{Patchscopes: A Unifying Framework for Inspecting Hidden Representations of Language Models}},journal={arXiv preprint arXiv:2401.06102},year={2024}}

@article{intrinsic,author={Armen Aghajanyan and Luke Zettlemoyer and Sonal Gupta},title={{Intrinsic Dimensionality Explains the Effectiveness of Language Model Fine-Tuning}},journal={arXiv preprint arXiv:2012.13255},year={2020}}

@article{lora,author={Edward J. Hu and Yelong Shen and Phillip Wallis and others},title={{LoRA: Low-Rank Adaptation of Large Language Models}},journal={arXiv preprint arXiv:2106.09685},year={2021}}

@article{llama,author={Aaron Grattafiori and Abhimanyu Dubey and Abhinav Jauhari and others},title={{The Llama 3 Herd of Models}},journal={arXiv preprint arXiv:2407.21783},year={2024}}

@article{qwen,author={An Yang and Anfeng Li and Baosong Yang and others},title={{Qwen3 Technical Report}},journal={arXiv preprint arXiv:2505.09388},year={2025}}

@article{meng,author={Kevin Meng and David Bau and Alex Andonian and Yonatan Belinkov},title={{Locating and Editing Factual Associations in GPT}},journal={arXiv preprint arXiv:2202.05262},year={2022}}

@article{arc,author={Peter Clark and Isaac Cowhey and Oren Etzioni and others},title={{Think You Have Solved Question Answering? Try ARC, the AI2 Reasoning Challenge}},journal={arXiv preprint arXiv:1803.05457},year={2018}}

@article{hella,author={Rowan Zellers and Ari Holtzman and Yonatan Bisk and Yejin Choi},title={{HellaSwag: Can a Machine Really Finish Your Sentence?}},journal={arXiv preprint arXiv:1905.07830},year={2019}}

@article{wino,author={Keisuke Sakaguchi and Ronan Le Bras and Chandra Bhagavatula and Yejin Choi},title={{WinoGrande: An Adversarial Winograd Schema Challenge at Scale}},journal={arXiv preprint arXiv:1907.10641},year={2019}}

@article{lambada,author={Denis Paperno and Germ{\'a}n Kruszewski and others},title={{The LAMBADA Dataset: Word Prediction Requiring a Broad Discourse Context}},journal={arXiv preprint arXiv:1606.06031},year={2016}}

@article{squad,author={Pranav Rajpurkar and Jian Zhang and Konstantin Lopyrev and Percy Liang},title={{SQuAD: 100,000+ Questions for Machine Comprehension of Text}},journal={arXiv preprint arXiv:1606.05250},year={2016}}

@article{gsm,author={Karl Cobbe and Vineet Kosaraju and Mohammad Bavarian and others},title={{Training Verifiers to Solve Math Word Problems}},journal={arXiv preprint arXiv:2110.14168},year={2021}}

@article{svamp,author={Arkil Patel and Satwik Bhattamishra and Navin Goyal},title={{Are NLP Models Really Able to Solve Simple Math Word Problems?}},journal={arXiv preprint arXiv:2103.07191},year={2021}}

@article{math,author={Dan Hendrycks and Collin Burns and Saurav Kadavath and others},title={{Measuring Mathematical Problem Solving With the MATH Dataset}},journal={arXiv preprint arXiv:2103.03874},year={2021}}

@inproceedings{vqav2, author={Yash Goyal and Tejas Khot and Douglas Summers-Stay and Dhruv Batra and Devi Parikh}, title={Making the {V} in {VQA} Matter: Elevating the Role of Image Understanding in Visual Question Answering}, booktitle={CVPR}, year={2017}}

@inproceedings{stitchllm,author={Bodun Hu and Shuozhe Li and Saurabh Agarwal and Myungjin Lee and Akshay Jajoo and Jiamin Li and Le Xu and others},title={{StitchLLM}: Serving {LLM}s, One Block at a Time},booktitle={ACL},year={2025},url={https://aclanthology.org/2025.acl-long.1305/}}

@article{nina,author={Takanori Kotama and Shun-ichiro Hayashi and Daichi Mukunoki and Tetsuya Hoshino and Takahiro Katagiri},title={{NinaXander}: Feasibility and Limits of Composing Frozen Language Models Across Architecture Families via a Shared Latent Space},journal={arXiv preprint arXiv:2609.38261v1},year={2026}}

@article{vent,author={Matt Gorbett and Suman Jana},title={{Ventriloquist LLMs}: Linear Alignment of Late-Stage Representations},journal={arXiv preprint arXiv:2603.18908v6},year={2026}}

@article{translatent,author={Alexander D. Greenhalgh and Mansi Phute and Aeree Cho and Matthew Hull and Alec Helbling and ShengYun Peng and Duen Horng Chau},title={{TransLatent}: A Unified Coordinate Frame for the Shared Geometry of Residual Layer Activations in Language Models},journal={arXiv preprint arXiv:2612.09098v3},year={2026}}

@article{chenstitch,author={Alan Chen and Jack Merullo and Alessandro Stolfo and Ellie Pavlick},title={Transferring Linear Features Across Language Models With Model Stitching},journal={arXiv preprint arXiv:2506.06609},year={2025}}

@article{globalmmlu,author={Shivalika Singh and Angelika Romanou and others},title={{Global MMLU}: Understanding and Addressing Cultural and Linguistic Biases in Multilingual Evaluation},journal={arXiv:2412.03304},year={2024}}

@article{tunedlens,author={Nora Belrose and Zach Furman and Logan Smith and others},title={Eliciting Latent Predictions from Transformers with the Tuned Lens},journal={arXiv preprint arXiv:2303.08112},year={2023}}

@inproceedings{csiszarik,author={Adri{\'a}n Csisz{\'a}rik and P{\'e}ter K{\H{o}}r{\"o}si-Szab{\'o} and {\'A}kos K. Matszangosz and Gergely Papp and D{\'a}niel Varga},title={Similarity and Matching of Neural Network Representations},booktitle={NeurIPS},year={2021}}

@article{hernandez,author={Adriano Hernandez and Rumen Dangovski and Peter Y. Lu and Marin Solja{\v{c}}i{\'c}},title={Model Stitching: Looking For Functional Similarity Between Representations},journal={arXiv preprint arXiv:2303.11277},year={2023}}

@inproceedings{limber,author={Jack Merullo and Louis Castricato and Carsten Eickhoff and Ellie Pavlick},title={Linearly Mapping from Image to Text Space},booktitle={ICLR},year={2023}}

@article{das,author={Atticus Geiger and Zhengxuan Wu and Christopher Potts and Thomas Icard and Noah D. Goodman},title={Finding Alignments Between Interpretable Causal Variables and Distributed Neural Representations},journal={arXiv preprint arXiv:2303.02536},year={2023}}

@inproceedings{feng,author={Jiahai Feng and Jacob Steinhardt},title={How do Language Models Bind Entities in Context?},booktitle={ICLR},year={2024}}

@misc{frankenstein,author={{Sentovara}},title={{Frankenstein} and {OMQ-8.1B}: Frozen Models of Different Families Chained by Affine Joints},year={2026},howpublished={Hugging Face model cards, December},note={\url{https://huggingface.co/Sentovara/Frankenstein}}}

@inproceedings{ioi,author={Kevin Ro Wang and Alexandre Variengien and Arthur Conmy and Buck Shlegeris and Jacob Steinhardt},title={Interpretability in the Wild: a Circuit for Indirect Object Identification in {GPT-2} small},booktitle={ICLR},year={2023}}

@article{evomerge,author={Takuya Akiba and Makoto Shing and Yujin Tang and Qi Sun and David Ha},title={Evolutionary Optimization of Model Merging Recipes},journal={Nature Machine Intelligence},year={2025}}

@article{caucheteux,author={Charlotte Caucheteux and Jean-R{\'e}mi King},title={Brains and Algorithms Partially Converge in Natural Language Processing},journal={Communications Biology},year={2022}}

@article{tang,author={Jerry Tang and Amanda LeBel and Shailee Jain and Alexander G. Huth},title={Semantic Reconstruction of Continuous Language from Non-Invasive Brain Recordings},journal={Nature Neuroscience},year={2023}}

@article{sperry,author={Roger W. Sperry},title={Hemisphere Deconnection and Unity in Conscious Awareness},journal={American Psychologist},volume={23},number={10},pages={723--733},year={1968}}

@article{gazzaniga,author={Michael S. Gazzaniga},title={Cerebral Specialization and Interhemispheric Communication: Does the Corpus Callosum Enable the Human Condition?},journal={Brain},volume={123},number={7},pages={1293--1326},year={2000}}

@article{funnell,author={Margaret G. Funnell and Paul M. Corballis and Michael S. Gazzaniga},title={Insights into the Functional Specificity of the Human Corpus Callosum},journal={Brain},volume={123},number={5},pages={920--926},year={2000}}

@article{semedo,author={Jo{\~a}o D. Semedo and Amin Zandvakili and Christian K. Machens and Byron M. Yu and Adam Kohn},title={Cortical Areas Interact through a Communication Subspace},journal={Neuron},volume={102},number={1},pages={249--259},year={2019}}

@article{haxby,author={James V. Haxby and J. Swaroop Guntupalli and Andrew C. Connolly and Yaroslav O. Halchenko and Bryan R. Conroy and M. Ida Gobbini and Michael Hanke and Peter J. Ramadge},title={A Common, High-Dimensional Model of the Representational Space in Human Ventral Temporal Cortex},journal={Neuron},volume={72},number={2},pages={404--416},year={2011}}

@article{safaie,author={Mostafa Safaie and Joanna C. Chang and Junchol Park and Lee E. Miller and Joshua T. Dudman and Matthew G. Perich and Juan A. Gallego},title={Preserved Neural Dynamics Across Animals Performing Similar Behaviour},journal={Nature},volume={623},number={7988},pages={765--771},year={2023}}

@article{berger,author={Theodore W. Berger and Robert E. Hampson and Dong Song and Anushka Goonawardena and Vasilis Z. Marmarelis and Sam A. Deadwyler},title={A Cortical Neural Prosthesis for Restoring and Enhancing Memory},journal={Journal of Neural Engineering},volume={8},number={4},pages={046017},year={2011}}

@article{vonmelchner,author={Laurie von Melchner and Sarah L. Pallas and Mriganka Sur},title={Visual Behaviour Mediated by Retinal Projections Directed to the Auditory Pathway},journal={Nature},volume={404},number={6780},pages={871--876},year={2000}}

@inproceedings{groger,author={Fabian Gr{\"o}ger and Shuo Wen and Maria Brbi{\'c}},title={Revisiting the Platonic Representation Hypothesis: An Aristotelian View},booktitle={ICML},year={2026},note={arXiv:2602.14486}}

@article{koepke,author={A. Sophia Koepke and Daniil Zverev and Shiry Ginosar and Alexei A. Efros},title={Back into {Plato}'s Cave: Examining Cross-modal Representational Convergence at Scale},journal={arXiv preprint arXiv:2604.18572},year={2026}}

@article{gideoni,author={Yonatan Gideoni and Yoav Gelberg and Tim G. J. Rudner and Yarin Gal},title={Persistent Representational Misalignment Induces Vision-Language Model Failures},journal={arXiv preprint arXiv:2610.25252},year={2026}}

@article{bangachev,author={Kiril Bangachev and Guy Bresler and Yury Polyanskiy},title={Representation Alignment Rests on Linear Structure},journal={arXiv preprint arXiv:2605.28870},year={2026}}

@inproceedings{engels,author={Joshua Engels and Eric J. Michaud and Isaac Liao and Wes Gurnee and Max Tegmark},title={Not All Language Model Features Are One-Dimensionally Linear},booktitle={ICLR},year={2025}}

@article{balestriero,author={Randall Balestriero and Yann LeCun},title={Proving and Improving the Platonic Representation Hypothesis with {JEPA}s},journal={arXiv preprint arXiv:2610.39302},year={2026}}

@inproceedings{braun,author={Dan Braun and Jordan Taylor and Nicholas Goldowsky-Dill and Lee Sharkey},title={Identifying Functionally Important Features with End-to-End Sparse Dictionary Learning},booktitle={NeurIPS},year={2024},note={arXiv:2405.12241}}

@inproceedings{dunefsky,author={Jacob Dunefsky and Philippe Chlenski and Neel Nanda},title={Transcoders Find Interpretable {LLM} Feature Circuits},booktitle={NeurIPS},year={2024},note={arXiv:2406.11944}}

@misc{ameisen,author={Emmanuel Ameisen and Jack Lindsey and Adam Pearce and Wes Gurnee and others},title={Circuit Tracing: Revealing Computational Graphs in Language Models},year={2025},howpublished={Transformer Circuits Thread},note={\url{https://transformer-circuits.pub/2025/attribution-graphs/methods.html}}}

@inproceedings{park,author={Kiho Park and Yo Joong Choe and Victor Veitch},title={The Linear Representation Hypothesis and the Geometry of Large Language Models},booktitle={ICML},year={2024},note={arXiv:2311.03658}}

@inproceedings{simkd,author={Defang Chen and Jian-Ping Mei and Hailin Zhang and Can Wang and Yan Feng and Chun Chen},title={Knowledge Distillation with the Reused Teacher Classifier},booktitle={CVPR},year={2022},note={arXiv:2203.14001}}

@article{fung,author={Maxwell Fung and Emaan Heidari},title={Emergent Computational Compatibility between Large Language Models},journal={arXiv preprint arXiv:2612.44953},year={2026}}

@misc{ikey,author={Yujia Zheng},title={Identifiable Key: Aligning Language Models with No Paired Data},year={2026},howpublished={Online technical article},note={\url{https://yjzheng.com/ikey/}}}

@article{dvlm,author={Kedi Chen and Chen Lin and Yutao Sun and Wei Zhang},title={Dual-Vocabulary Language Model for Cross-Tokenizer Distillation},journal={arXiv preprint arXiv:2609.33816},year={2026}}

@article{keypaper,author={Vivien Cheng and Jerry Liu and Stuart H. Sul and Yasa Baig and Morris Yau and Christopher R{\'e}},title={{Plato's Key}: The Shared Geometry of Language Models},journal={arXiv preprint arXiv:2612.33762},year={2026}}

@inproceedings{bengio2015,author={Samy Bengio and Oriol Vinyals and Navdeep Jaitly and Noam Shazeer},title={Scheduled Sampling for Sequence Prediction with Recurrent Neural Networks},booktitle={NeurIPS},year={2015}}

@inproceedings{agarwal2024,author={Rishabh Agarwal and Nino Vieillard and Yongchao Zhou and Piotr Stanczyk and Sabela Ramos and Matthieu Geist and Olivier Bachem},title={On-Policy Distillation of Language Models: Learning from Self-Generated Mistakes},booktitle={ICLR},year={2024},note={arXiv:2306.13649}}

@inproceedings{balogh,author={Andr{\'a}s Balogh and M{\'a}rk Jelasity},title={How Not to Stitch Representations: Task Loss Matching vs Direct Matching},booktitle={AAAI},volume={39},number={15},pages={15472--15480},year={2025},note={arXiv:2412.11299}}

@inproceedings{smith2025,author={Damian Smith and Harvey Mannering and Antonia Marcu},title={Functional Alignment Can Mislead: Examining Model Stitching},booktitle={ICML},volume={267},year={2025}}

@inproceedings{psr,author={Satinder Singh and Michael R. James and Matthew R. Rudary},title={Predictive State Representations: A New Theory for Modeling Dynamical Systems},booktitle={UAI},year={2004},note={arXiv:1207.4167}}

@inproceedings{shai,author={Adam Shai and Paul M. Riechers and others},title={Transformers Learn Factored Representations},booktitle={ICML},year={2026},note={arXiv:2602.02385}}

@inproceedings{valeriani,author={Lucrezia Valeriani and Diego Doimo and Francesca Cuturello and Alessandro Laio and Alessio Ansuini and Alberto Cazzaniga},title={The Geometry of Hidden Representations of Large Transformer Models},booktitle={NeurIPS},year={2023},note={arXiv:2302.00294}}

@misc{elhage,author={Nelson Elhage and Tristan Hume and Catherine Olsson and Nicholas Schiefer and Tom Henighan and Shauna Kravec and Zac Hatfield-Dodds and Robert Lasenby and Dawn Drain and Carol Chen and Roger Grosse and Sam McCandlish and Jared Kaplan and Dario Amodei and Martin Wattenberg and Christopher Olah},title={Toy Models of Superposition},year={2022},howpublished={Transformer Circuits Thread},note={arXiv:2209.10652}}
